\documentclass[10pt,twocolumn,letterpaper]{article}

\usepackage[pagenumbers]{cvpr} 

\usepackage{cuted}      
\usepackage{currfile}   
\usepackage{caption}
\usepackage{multirow}
\usepackage{makecell}
\usepackage{algorithm}
\usepackage{algpseudocode}

\newcommand{\TODO}[1]{\textbf{\color{red}[TODO: #1]}}
\newcommand{\note}[1]{{\color{blue}[#1]}}
\renewcommand{\TODO}[1]{}
\renewcommand{\note}[1]{}
\usepackage{amssymb}
\usepackage{bbm}
\newcommand{\ignore}[1]{}

\usepackage{amsthm}
\usepackage{enumitem}

\newtheorem{proposition}{Proposition}

\definecolor{cvprblue}{rgb}{0.21,0.49,0.74}
\usepackage[pagebackref,breaklinks,colorlinks,allcolors=cvprblue]{hyperref}

\usepackage{comment}

\def\confName{CVPR}
\def\confYear{2027}

\title{Scene-Level Conformal Guarantees for Bird's-Eye-View Object Detection with Per-Axis Uncertainty Scales}

\author{Mehak Saleem\\
University of California, Riverside\\
{\tt\small mehak.saleem@email.ucr.edu}
\and
Eunjeong Hyeon\\
University of California, Riverside\\
{\tt\small eunjeong.hyeon@email.ucr.edu}
}

\begin{document}
\maketitle
\begin{abstract}
Autonomous vehicles plan their motion around the bounding boxes predicted for surrounding objects' locations, and underestimated prediction can cause an unsafe maneuver. Thus, quantifying prediction uncertainty and providing statistical bounds on the errors are crucial. Conformal prediction (CP) provides such bounds by enlarging predicted boxes to contain the true boxes with a guaranteed probability. Under object-level calibration, however, this guarantee holds only on average over objects, not within each driving scene. Detections in a scene share weather, traffic, and sensor conditions, so coverage failures concentrate in difficult scenes.
This paper shifts the guarantee from the object to the scene: The proposed post-hoc method guarantees that a prescribed fraction of the objects detected in a new scene lie entirely within their expanded bird’s-eye-view boxes. 
To limit excessive conservativeness in conformal prediction region, the per-axis adaptive uncertainty scaling method is proposed, which adapts each object's expansion margins along the longitudinal and lateral directions.
The proposed method is validated by applying four different detectors on nuScenes and Waymo datasets and compared to baseline methods including the object-level CP and hierarchical CP. The results show that our method increases percentage of scenes satisfying the required within-scene coverage by 15.6--34.8 percentage points compared to the baselines. Additionally, the per-axis adaptive uncertainty scaling lowers the median area ratio of the expanded boxes by 18.8–44\% relative to unscaled calibration. 
\end{abstract}

\section{Introduction}
\label{sec:intro}

Accurate 3D object detection is fundamental to autonomous driving, where motion planning depends on the estimated positions, dimensions, and orientations of surrounding objects. Although modern multi-modal detectors have substantially improved localization accuracy on large-scale driving benchmarks ~\cite{caesar2020nuscenes,sun2020waymo,yin2021center,bai2022transfusion,liu2023bevfusion}, their localization errors continue to vary with object distance, occlusion, traffic density, environmental conditions, and sensor limitations ~\cite{wang2020train,dong2023benchmarking}. A predicted bounding box is a point estimate, which gives the most likely location and extent of an object, but it does not indicate how far the true extent may deviate from the prediction. The detection confidence score does not provide this information either, because it is not calibrated as a measure of localization error. This uncertainty information matters for motion planning; an underestimated bounding box may lead to an incorrect assessment of the space available for a maneuver, potentially compromising safety. Safe motion planning therefore requires calibrated localization error bounds for detected objects.

Localization uncertainty has been studied using probabilistic detectors~\cite{he2019bounding,choi2019gaussianyolov3,meyer2019lasernet,feng2019heteroscedastic}, Monte Carlo dropout and deep ensembles~\cite{miller2018dropout,lakshminarayanan2017ensembles,kendall2017uncertainties}, and post-hoc estimators such as LidarMetaDetect, MC-GLM, and Query2Uncertainty~\cite{riedlinger2025lmd,zhang2026mcglm,beemelmanns2026query2uncertainty}. These approaches often require modified detector training or multiple forward passes, and their uncertainty estimates may remain miscalibrated
\cite{guo2017calibration,kuppers2020multivariate}. While these methods estimate or recalibrate predictive uncertainty, they generally do not provide coverage guarantees that the true box lies within the predicted uncertainty region with a stated probability \cite{harakeh2021estimating}.

Conformal prediction (CP) \cite{vovk2005algorithmic} addresses this  limitation by providing finite-sample coverage without assumptions on the error distribution, under exchangeability. Applied to object detection, CP accounts for localization errors by expanding predicted bounding boxes. De Grancey et al.~\cite{de2022object} use coordinate-wise Bonferroni correction and And\'eol et al.~\cite{andeol2023confident} use maximum-over-coordinate scores with additive or box-size-normalized margins; both also investigate image-wise calibration, including coverage of a prescribed fraction of ground-truth bounding boxes within an image. And\'eol et al. additionally study box-wise and pixel-wise recall through conformal risk control~\cite{angelopoulos2024conformal}. Timans et al. \cite{timans2024adaptive} address classification uncertainty with two-step calibration and max-rank correction~\cite{timans2023maxrank}, and Ries et al. normalize coordinate residuals by predicted uncertainty~\cite{ries2026probabilistic}. These developments provide object-level or image-wise guarantees, but do not directly establish the desired high-probability coverage of detections within a given multi-frame driving scene.

The distinction between object-level and scene-level coverage is particularly consequential for vehicle perception, as detections within a driving scene share environmental and sensor conditions, including weather, lighting, traffic density, and sensor state, potentially inducing correlated localization errors. 
Consequently, uncovered detections may concentrate in difficult scenes while accurate detections in easier scenes keep the pooled coverage at its nominal level.


Grouped-data methods address related but different targets. Hierarchical conformal prediction (HCP) studies pooling and subsampling in hierarchical data~\cite{dunn2023hierarchical} and marginal coverage for an observation from a new group~\cite{lee2023hierarchical}. However, such marginal coverage does not guarantee a prescribed fraction of observations to be covered within that group with high probability. Duchi et al.~\cite{duchi2025predictive} establish this type of within-environment guarantee through multi-environment conformal calibration. To our knowledge, it has not been applied to bird's-eye-view (BEV) object detection in multi-frame driving scenes. Building on this principle, this work proposes a scene-level conformal calibration method for complete oriented BEV bounding-box containment, using an uncertainty-adaptive box-containment nonconformity score.

The proposed method addresses three challenges for a frozen 3D object detector: complete BEV bounding-box containment, scene-level coverage, and prediction-region efficiency.

First, the nonconformity score is constructed from the maximum extent by which the four ground-truth bounding box corners exceed the predicted bounding box along its longitudinal and lateral axes. The two directional residuals are combined into a joint box-containment nonconformity score, so a detection is covered only when its complete ground-truth BEV bounding box lies inside the expanded prediction region,
rather than relying on separate coordinate-wise calibration. 

Second, building on the multi-environment split conformal procedure \cite{duchi2025predictive}, scene-level calibration treats a complete driving scene rather than an individual detection as a calibration unit. This allows dependence among detections within scenes, requiring exchangeability only across calibration and future scenes, conditional on the fixed development data. Under this assumption, the procedure guarantees that, with probability at least \(1-\alpha\), at least a fraction \(1-\beta\) of matched detections in a future scene have their complete ground-truth BEV bounding boxes contained within their prediction regions. 
The stated guarantee applies to matched detections (true positives) and does not account for missed objects (false negatives) noted in prior work ~\cite{andeol2023confident,timans2024adaptive}.

Third, a potential challenge in adopting scene-level conformal calibration is increased conservativeness, as stronger scene-level protection may require larger prediction regions, limiting their utility for downstream motion planning. To mitigate this, post-hoc per-axis adaptive uncertainty scaling is introduced to improve prediction-region efficiency while preserving the scene-level coverage guarantee ~\cite{papadopoulos2008normalized,romano2019conformalized}. The procedure operates on frozen detectors without retraining or additional detector forward passes.
The main contributions of this work are as follows.
\begin{itemize}
    \item This work introduces a novel scene-level conformal calibration method for BEV detection in driving scenes by proposing a joint box-containment nonconformity score, requiring exchangeability only across scenes.

    \item This work develops a post-hoc, per-axis adaptive uncertainty scaling approach that reduces prediction-region conservativeness under scene-level calibration without retraining the detector while preserving scene-level validity.
    
    \item This work conducts a comprehensive empirical analysis across four detectors and two datasets showing that object-level conformal calibration and hierarchical conformal prediction achieve approximately nominal pooled coverage while leaving many driving scenes below the required within-scene coverage.
\end{itemize}

\section{Problem Formulation}
\label{sec:problem_formulation}

\begin{figure*}[t]
    \centering
    \includegraphics[width=\textwidth]{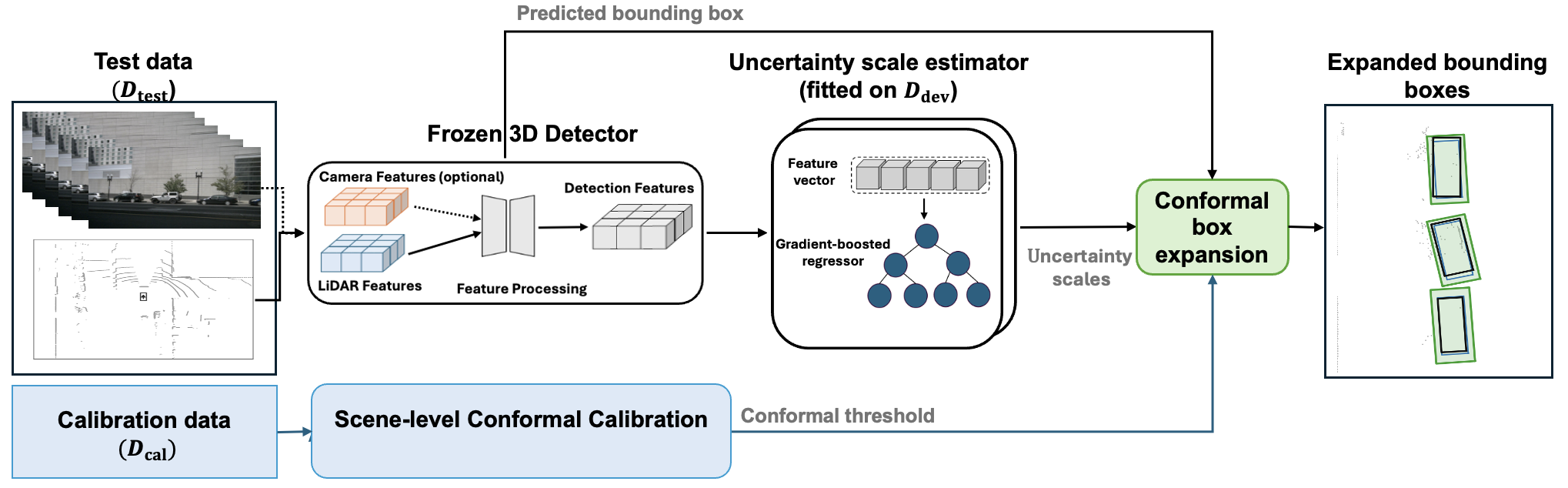}
  \caption{\textbf{Overview of the proposed scene-level conformal calibration framework with per-axis uncertainty scales.} Development data ($D_{\mathrm{dev}}$) trains directional uncertainty scale estimators, while calibration data ($D_{\mathrm{cal}}$) determines the scene-level conformal threshold. During inference, a frozen 3D detector processes test data ($D_{\mathrm{test}}$) to produce BEV bounding boxes and inference-time features, which are used to estimate directional uncertainty scales and adaptively expand the predicted boxes using the calibrated threshold. In the expanded bounding boxes, black denotes the ground-truth box, blue denotes the predicted bounding box, and green denotes the conformal prediction region. The dotted camera branch indicates the optional camera modality, as two of the four detectors are LiDAR-only. 
  }
    \label{fig:overview}
\end{figure*}

Consider an ego vehicle that perceives its surroundings with camera and/or LiDAR sensors through a pretrained, frozen 3D object detector. For each detected object, the detector predicts a 3D bounding box that encodes the object’s position, dimensions, and orientation. Since this work considers BEV bounding-box containment, focusing on horizontal localization for ground-plane motion planning, both predicted and ground-truth 3D bounding boxes are reduced to their oriented BEV bounding boxes $(x,y,l,w,\psi)$, excluding height and vertical position. Predicted bounding boxes are subject to errors in position, size, and orientation; consequently, they may not enclose the true spatial extent of surrounding objects.
To account for these errors, each predicted BEV box is expanded into a conformal prediction region that is calibrated to contain its ground-truth box. The resulting regions are calibrated bounds on localization uncertainty for downstream application, such as collision avoidance and motion planning.

Consider a pretrained, frozen object detector producing BEV bounding boxes. The detector is applied to driving scenes, where each scene is a short, temporally contiguous sequence of frames recorded during a single drive, and each frame may contain multiple object detections. Detections within a scene share environmental and sensor conditions, so their localization errors may be statistically dependent. 

Scene $k$ is represented as: $S_k = ((X_{k,i}, \hat{B}_{k,i}, B_{k,i}))_{i=1}^{n_k}$,
where $X_{k,i}$ denotes \emph{an inference-time feature vector} for detection $i$, $\hat B_{k,i}$ is the predicted BEV bounding box, $B_{k,i}$ is the corresponding ground-truth BEV bounding box for the $i$-th detection, and $n_k \geq 1$ denotes the total number of matched detections in scene $k$. Each BEV bounding box represents a closed planar region in $\mathbb{R}^2$.

The proposed formulation assumes that the $K$ calibration scenes $\mathcal S_1,\ldots,\mathcal S_K$ and a future scene $\mathcal S_{K+1}$ are exchangeable, conditional on the development data $D_{\mathrm{dev}}$ used to fix the uncertainty-scale estimation procedure before conformal calibration (see \cref{sec:method}). This assumption applies to complete scenes rather than individual detections; no independence or exchangeability is required among detections within a scene.

Let $\hat q \geq 0$ denote the conformal threshold determined from the calibration scenes. For each detection, let $\widetilde B_{k,i}(\hat q)$ denote the conformal prediction region obtained by expanding $\hat B_{k,i}$ along its local longitudinal and lateral axes. 
The conformal threshold $\hat q$, combined with the
estimated uncertainty scales, determines detection-specific expansion margins. The \textit{within-scene detection coverage} is defined as the fraction of matched detections whose complete ground-truth BEV bounding boxes are contained within their corresponding conformal prediction regions.

\begin{equation}
\label{eq:scene_coverage_fraction}
\operatorname{Cov}_k(\hat q)
=
\frac{1}{n_k}
\sum_{i=1}^{n_k}
\mathbf 1
\left[
B_{k,i}\subseteq\widetilde B_{k,i}(\hat q)
\right].
\end{equation}

The objective is to determine a conformal threshold $\hat q$ from the calibration scenes such that with probability at least $1-\alpha$, a future scene achieves at least $1-\beta$ within-scene detection coverage: 
\begin{equation}
\label{eq:scene_box_coverage}
\mathbb P\left[
\operatorname{Cov}_{K+1}(\hat q)
\geq1-\beta
\right]
\geq1-\alpha.
\end{equation}
Here, $\beta$ denotes the maximum permitted fraction of uncovered matched detections within a scene, while $\alpha$ controls the probability that a future scene fails to meet this requirement. This probability is marginal over the calibration and future scene data, conditional on the development data because the uncertainty-scale estimation procedure is conducted over development data alone and therefore remains as a fixed function on the calibration and future scenes.

\section{Method}
\label{sec:method}
The proposed method constructs conformal prediction regions by expanding predicted BEV bounding boxes along their longitudinal and lateral axes. Directional bounding-box residuals measure the expansion required for complete ground-truth bounding-box containment, while uncertainty scale estimation accounts for variations in localization errors across detections and directions. These residuals are normalized by the estimated scales and combined into a joint box-containment nonconformity score. Scene-level conformal calibration aggregates these scores within and across calibration scenes to determine a shared conformal threshold $\hat q$. At inference, the calibrated threshold and estimated uncertainty scales determine the detection-specific conformal prediction regions, as illustrated in \cref{fig:overview}.

\subsection{Construction of the Nonconformity Score}
\label{sec:box_score}
The proposed joint box-containment nonconformity score combines directional bounding-box residuals normalized by per-axis adaptive uncertainty scales. The resulting score characterizes complete ground-truth BEV bounding-box containment within the expanded prediction region.
For readability, scene \(k\) and detection \(i\) indices are omitted in this subsection.

\paragraph{Directional bounding-box residuals.}
Directional bounding-box residuals measure the maximum extent by which the ground-truth bounding box exceeds the predicted bounding box along its longitudinal and lateral axes.
Let the predicted BEV bounding box be represented by
$\hat B=(\hat{\mathbf p},\hat\ell,\hat w,\hat\psi)$,
where $\hat{\mathbf p}$ is the predicted center, $\hat\ell$ and $\hat w$ are the predicted length and width, and $\hat\psi$ is the predicted yaw of the box. The unit vectors along its longitudinal and lateral directions are defined as
\begin{equation}
\begin{aligned}
\mathbf e_{\mathrm{lon}}
&=(\cos\hat\psi,\sin\hat\psi),\\
\mathbf e_{\mathrm{lat}}
&=(-\sin\hat\psi,\cos\hat\psi).
\end{aligned}
\end{equation}

Let $\{\mathbf c_r\}_{r=1}^{4}$ denote the corners of the matched ground-truth BEV bounding box $B$. For each direction $a\in\{\mathrm{lon},\mathrm{lat}\}$, the directional bounding-box residual is defined as
\begin{equation}
\label{eq:box_residuals}
d^a(\hat B,B)
=
\max_{r=1,\ldots,4}
\left|
\left\langle
\mathbf c_r-\hat{\mathbf p},
\mathbf e_a
\right\rangle
\right|
-h_a,
\end{equation}
where $h_{\mathrm{lon}}=\hat\ell/2$ and
$h_{\mathrm{lat}}=\hat w/2$ are the corresponding predicted half-extents.
A positive directional residual indicates the additional symmetric expansion required along the corresponding axis to contain the ground-truth bounding box. By considering all four ground-truth corners, the residuals capture the combined spatial effects of errors in object position, size, and orientation. When both directional residuals are non-positive, the ground-truth bounding box is already contained within the predicted bounding box.

\paragraph{Uncertainty scale estimation.}
The uncertainty level of the predicted bounding boxes can vary across object detections and also between longitudinal and lateral axes. Thus, a fixed expansion margin cannot account for these variations, which may enlarge CP region excessively. To address this, this work estimates separate per-axis uncertainty scales from inference-time features to determine detection-specific expansion margins along each axis.

Separate histogram gradient-boosted quantile regressors \cite{friedman2001greedy} are fitted on $\ D_{\mathrm{dev}}$ for the longitudinal and lateral directional bounding-box residuals. Each regressor estimates the conditional $\tau$-quantile of its corresponding residual using pinball loss \cite{koenker1978regression,steinwart2011estimating}, with $\tau=1-\beta=0.90$. This choice aligns these estimated uncertainty scales with the within-scene $(1-\beta)$-quantile targeted by the conformal calibration. Pinball loss directly targets the corresponding conditional quantile without imposing distributional assumptions on localization errors.

The inference-time feature vector $X$ consists of detection confidence, predicted speed, logarithmic sensor range, nearest-neighbor distance, and the sine and cosine of the predicted heading relative to the sensor line of sight. All features are computed from the detector predictions and available sensor information, without requiring ground-truth annotations at inference.

For each direction $a\in\{\mathrm{lon},\mathrm{lat}\}$,
let $g^a(X)$ denote the quantile regressor fitted on $D_{\mathrm{dev}}$,
which estimates
\begin{equation}
g^a(X) \approx
Q_{\tau}\left(d^a(\hat B,B)\mid X\right),
\qquad \tau=0.90.
\end{equation}

\noindent Here, $Q_\tau(\cdot\mid X)$ denotes the conditional
$\tau$-quantile given features $X$. Since the directional bounding-box residuals can also be negative, their predicted quantiles are not guaranteed to be strictly positive. A positive lower bound is therefore imposed on each estimated uncertainty scale to ensure well-defined normalized box-containment nonconformity scores. Let $\mathcal X_{\mathrm{dev}}$ denote the feature vectors of detections in the development set. The lower bound and estimated uncertainty scales for longitudinal and lateral axes are defined as
\begin{equation}
\label{eq:uncertainty_scale}
\begin{aligned}
\epsilon_a &=
\max\left\{
\epsilon_{\min},
Q_{0.01}
\left(
\{g^a(X):X\in\mathcal X_{\mathrm{dev}}\}
\right)
\right\},\\
\hat u^a(X)
&=
\max\left\{g^a(X),\epsilon_a\right\},
\end{aligned}
\end{equation}

\noindent where $Q_{0.01}$ denotes the empirical first percentile of the fitted regressor outputs, and $\epsilon_{\min}>0$ is a fixed minimum spatial scale. Both are  determined on $D_{\mathrm{dev}}$ before calibration and remain fixed during inference. Consequently, the estimated per-axis adaptive uncertainty scales $\hat u^{\mathrm{lon}}(X)$ and $\hat u^{\mathrm{lat}}(X)$ are strictly positive, ensuring well-defined normalized box-containment nonconformity scores. Since the scales are fitted independently of the calibration scenes, their use preserves the subsequent within-scene detection coverage obtained through scene-level conformal calibration.

\paragraph{Joint box-containment nonconformity score.}
The directional bounding-box residuals are normalized by their corresponding estimated per-axis adaptive uncertainty scales and combined into a joint box-containment nonconformity score:
\begin{equation}
\label{eq:box_score}
s(X,\hat B,B)
=
\max\left\{
0,\,
\frac{d^{\mathrm{lon}}(\hat B,B)}
{\hat u^{\mathrm{lon}}(X)},\,
\frac{d^{\mathrm{lat}}(\hat B,B)}
{\hat u^{\mathrm{lat}}(X)}
\right\}.
\end{equation}

The maximum aggregation follows the max-score strategy used in conformal object detection \cite{andeol2023confident}, combining the normalized longitudinal and lateral residuals into a joint box-containment nonconformity score. The zero term ensures that the score is nonnegative, so the resulting conformal expansion margins are nonnegative.
For any non-negative expansion threshold $q\geq0$, define the expanded bounding box
\begin{equation}
\label{eq:expanded_bev_box}
\widetilde B_q(X,\hat B)
=
\operatorname{Rect}\left(
\hat{\mathbf p},
\hat\ell+2q\hat u^{\mathrm{lon}}(X),
\hat w+2q\hat u^{\mathrm{lat}}(X),
\hat\psi
\right).
\end{equation}
Here, $\operatorname{Rect}$ denotes the BEV
rectangular prediction region specified by its center, length,
width, and yaw. The factor of two accounts for
symmetric expansion by $q\hat u^a(X)$ on both
sides of each axis, while preserving the
predicted center and orientation.
By construction, the box-containment nonconformity score satisfies
\begin{equation}
\label{eq:score_containment_equivalence}
s(X,\hat B,B)\leq q
\quad\Longleftrightarrow\quad
B\subseteq\widetilde B_q(X,\hat B).
\end{equation}
Thus, the score directly characterizes complete ground-truth bounding-box containment within the expanded prediction region. For detection $i$ in scene $k$, the resulting conformal prediction region at threshold $q$ is denoted by
\begin{equation}
\widetilde B_{k,i}(q)
:=
\widetilde B_q(X_{k,i},\hat B_{k,i}).
\end{equation}
The final conformal prediction region is obtained
by setting $q=\hat q$ after scene-level calibration.

\subsection{Scene-Level Conformal Calibration}
\label{sec:scene_calibration}
Scene-level calibration first aggregates box-containment nonconformity scores within each calibration scene to cover at least a fraction $1-\beta$ of its detections, and then determines the conformal threshold across scenes.

For calibration scene $k$, let
$s_{k,i}=s(X_{k,i},\hat B_{k,i},B_{k,i})$
denote the nonconformity score of detection $i$, and let
$s_{k,(1)}\leq\cdots\leq s_{k,(n_k)}$
denote the ordered scores. The
scene-level nonconformity score for each scene is defined as
\begin{equation}
\label{eq:scene_score}
T_k =
s_{k,(\lceil(1-\beta)n_k\rceil)}.
\end{equation}

This empirical quantile corresponds to the smallest threshold for which at least a fraction $1-\beta$ of detections within scene $k$ have their ground-truth BEV bounding boxes fully contained within their conformal prediction regions.  By
\cref{eq:score_containment_equivalence,eq:scene_coverage_fraction},
\begin{equation}
\label{eq:scene_coverage_equivalence}
T_k\leq\hat q
\quad\Longleftrightarrow\quad
\operatorname{Cov}_k(\hat q)\geq1-\beta.
\end{equation}

Let $T_{(1)}\leq\cdots\leq T_{(K)}$ denote the
ordered scene-level nonconformity scores of the
$K$ calibration scenes in $D_{\mathrm{cal}}$.
The conformal threshold is obtained as
\begin{equation}
\label{eq:scene_conformal_quantile}
\hat q=T_{(r)},\qquad
r=\left\lceil(K+1)(1-\alpha)\right\rceil,
\end{equation}
with $\hat q=+\infty$ when $r>K$. Under the scene-level exchangeability assumption
established in \cref{sec:problem_formulation},
the scene-level nonconformity scores are also
exchangeable, since the scoring procedure is
fixed independently of the calibration scenes.
The split-conformal threshold therefore satisfies
\begin{equation}
\mathbb P\left[
T_{K+1}\leq\hat q
\right]\geq1-\alpha.
\end{equation}
Combined with \cref{eq:scene_coverage_equivalence},
this establishes the finite-sample scene-level
coverage guarantee in \cref{eq:scene_box_coverage}. Complete algorithm is provided in the supplementary material (Sec.~S1).


\section{Experiments and Results}
\label{sec:experiments_results}

\subsection{Experimental Setup}
\label{sec:experimental_setup}

\paragraph{Dataset and evaluation protocol:}
Experiments are conducted on the nuScenes validation split \cite{caesar2020nuscenes}, comprising 150 scenes (6,019 annotated keyframes) not used for detector training, and the Waymo Open
Dataset v2.0.1 validation split \cite{sun2020waymo}, comprising
202 segments (8,069 keyframes), hereafter referred to as scenes.
For both datasets, each approximately 20\,s scene is sampled at
2\,Hz and partitioned into disjoint development, calibration,
and test sets, $D_{\mathrm{dev}}$, $D_{\mathrm{cal}}$, and
$D_{\mathrm{test}}$. The splits contain 60/45/45 scenes for
nuScenes and 62/70/70 scenes for Waymo, respectively.
The development set is used to fit the uncertainty-scale models
and select hyperparameters, the calibration set to determine
conformal thresholds, and the test set to report the fixed-split results. 

For both datasets, predictions with confidence scores $\geq 0.05$ are matched to ground truth using a greedy, one-to-one matching procedure with a 2\,m Euclidean BEV center-distance threshold \cite{caesar2020nuscenes}. Only matched true-positive detections are evaluated, considering the car class on nuScenes and the vehicle class on Waymo. The same matching criterion is applied to all detectors, each producing its own set of matches. One Waymo test scene contains no matched detections and is excluded from SSR evaluation.
The primary operating point is $\alpha=\beta=0.10$.


\paragraph{Detector details:}
Four frozen pretrained detectors are evaluated: the camera--LiDAR fusion models BEVFusion \cite{liu2023bevfusion} and DeepInteraction \cite{yang2022deepinteraction}, and the LiDAR-only models TransFusion-L \cite{bai2022transfusion} and CenterPoint \cite{yin2021center}. All four detectors use their respective nuScenes-trained checkpoints, without fine-tuning on Waymo. The first three use query-based detection heads, while CenterPoint decodes heat-map peaks. BEVFusion and DeepInteraction fuse six surround-view cameras with LiDAR on nuScenes, whereas TransFusion-L and CenterPoint use LiDAR only. All detectors aggregate the current keyframe with preceding LiDAR sweeps, selected deterministically. On Waymo, LiDAR and camera inputs are adapted to the nuScenes format. BEVFusion accepts a variable number of views and receives the five Waymo cameras, whereas DeepInteraction requires exactly six views and additionally receives a black rear view. All adaptation choices were determined using $ D_{\mathrm{dev}}$ only, without accessing calibration or test scenes (see supplementary material, Sec.~S2). 

\begin{table*}[t]
\centering
\caption{\textbf{Comparison of calibration methods across two datasets and four frozen detectors.}
All methods use per-axis adaptive scaling
with $\alpha=\beta=0.10$.
\emph{$\mathrm{Cov}_{p}$}: pooled detection coverage.
\emph{SSR}: percentage of test scenes with at least 90\% within-scene detection coverage.
\emph{AR}: median prediction-region area ratio.}
\label{tab:calibration_comparison}

\setlength{\tabcolsep}{4pt}
\renewcommand{\arraystretch}{1.10}
\small








\begin{tabular}{@{}llccccccccc@{}}
\toprule
\multirow{2}{*}{Dataset}
& \multirow{2}{*}{Detector}
& \multicolumn{3}{c}{Object-level}
& \multicolumn{3}{c}{HCP}
& \multicolumn{3}{c}{Scene-level (ours)} \\
\cmidrule(lr){3-5}
\cmidrule(lr){6-8}
\cmidrule(lr){9-11}
& & $\mathrm{Cov}_{p}$ (\%) & SSR (\%) & AR
  & $\mathrm{Cov}_{p}$ (\%) & SSR (\%) & AR
  & $\mathrm{Cov}_{p}$ (\%) & SSR (\%) & AR \\
\midrule

\multirow{4}{*}{nuScenes}
& BEVFusion
& 91.3 & 71.1 & 2.02
& 91.8 & 75.6 & 2.04
& 95.8 & \textbf{95.6} & 2.33 \\

& DeepInteraction
& 91.7 & 66.7 & 2.27
& 92.4 & 71.1 & 2.31
& 95.9 & \textbf{93.3} & 2.64 \\

& TransFusion-L
& 91.3 & 75.6 & 1.99
& 91.7 & 75.6 & 2.01
& 94.3 & \textbf{91.1} & 2.18 \\

& CenterPoint
& 91.1 & 62.2 & 2.15
& 91.9 & 71.1 & 2.20
& 96.1 & \textbf{95.6} & 2.58 \\

\midrule

\multirow{4}{*}{Waymo}
& BEVFusion
& 90.7 & 66.7 & 1.82
& 90.8 & 71.0 & 1.83
& 94.4 & \textbf{92.8} & 2.00 \\
& DeepInteraction
& 90.6 & 65.2 & 2.19
& 91.9 & 73.9 & 2.24
& 94.3 & \textbf{94.2} & 2.40 \\
& TransFusion-L
& 90.4 & 58.0 & 1.71
& 91.3 & 71.0 & 1.74
& 94.5 & \textbf{92.8} & 1.90 \\
& CenterPoint
& 89.9 & 59.4 & 2.16
& 90.4 & 62.3 & 2.19
& 93.4 & \textbf{92.8} & 2.39 \\

\bottomrule
\end{tabular}
\end{table*}

\paragraph{Inference-time features:}
All regressors use the same inference-time feature vector $X$ consisting of six numerical inputs: detection confidence, predicted speed, logarithmic sensor range, nearest-neighbor distance, and the sine and cosine of relative heading. Predicted speed is computed as $\sqrt{v_x^2+v_y^2}$, and logarithmic range as $\log(\max(r,10^{-3}))$, where $r$ is the BEV Euclidean distance from the LiDAR sensor to the predicted box center. Nearest-neighbor distance is the minimum BEV center-to-center distance to another detection of any class in the same keyframe, using predictions with confidence $\geq 0.05$ before ground-truth matching. This distance is capped at $99$\,m, which is also assigned when no neighbor exists. Relative heading is defined as $\phi=\operatorname{wrap}_{\pi}(\hat\psi-\theta)$, where $\hat\psi$ is the predicted box yaw (orientation) and $\theta$ is the sensor-to-box azimuth. Both angles are expressed in the ego frame ($+x$ forward, $+y$ left). These features were selected by greedy forward selection from 11 candidate runtime features, using out-of-fold pinball loss under scene-grouped 5-fold cross-validation on $ D_{\mathrm{dev}}$.

\paragraph{Uncertainty-scale model implementation:}
The uncertainty-scale models are implemented using histogram gradient-boosted quantile regressors with pinball loss at $\tau=0.90$. For uniform uncertainty scaling, a single regressor estimates the conditional quantile of the signed maximum directional residual,
producing a shared scale $\hat u(X)$ for both axes. For per-axis adaptive uncertainty scaling, separate regressors estimate the longitudinal and lateral residual quantiles, producing $\hat u^{\mathrm{lon}}(X)$ and $\hat u^{\mathrm{lat}}(X)$ defined in the methodology. All regressors use a learning rate of 0.15, 80 iterations, 15 leaves, and at least 200 samples per leaf. Model fitting and hyperparameter selection use only $D_{\mathrm{dev}}$.
The floor in \cref{eq:uncertainty_scale} uses $\epsilon_{\min}=0.075$\,m, the LiDAR voxel size used in preprocessing. Additional details on inference-time features and
uncertainty-scale estimation are provided in the supplementary material (Sec.~S3).

\paragraph{Comparison configurations:}
Hierarchical conformal prediction
\cite{lee2023hierarchical} is included as a baseline, using a group-weighted conformal quantile that accounts for varying numbers of detections across scenes. Additionally, three uncertainty-scaling configurations are evaluated: \emph{unscaled or no scaling}, using raw directional bounding-box residuals ($s(\hat B,B)=\max\{ 0, d^{\mathrm{lon}}(\hat B,B), d^{\mathrm{lat}}(\hat B,B)\}$); \emph{uniform uncertainty scaling}, using a single learned detection-specific scale $\hat u(X)$ shared across both axes; and \emph{per-axis adaptive uncertainty scaling}, using separate learned longitudinal and lateral uncertainty scales defined in
\cref{eq:uncertainty_scale}. All configurations use the same joint box-containment nonconformity score in \cref{eq:box_score} with the corresponding uncertainty-scaling choice and are evaluated under object-level calibration, which pools detection scores, and scene-level calibration, which aggregates scores within each scene in \cref{eq:scene_score}. Further implementation details of the calibration
baselines are provided in the supplementary material
(Sec.~S4).

\paragraph{Evaluation metrics:}
Performance is evaluated on $D_{\mathrm{test}}$ in terms of key properties of conformal prediction \cite{timans2024adaptive}: validity and efficiency.

\textbf{Scene-level validity:} The primary validity metric is the \emph{Scene Success Rate} (SSR), the fraction of test scenes for which within-scene detection coverage reaches $1-\beta$:

\begin{equation}
\label{eq:scene_success_rate}
\mathrm{SSR}=\frac{1}{K_{\mathrm{eval}}}
\sum_{k=K+1}^{K+K_{\mathrm{eval}}}
\mathbbm{1}\!\left[\mathrm{Cov}_k(\hat q)\geq 1-\beta\right],
\end{equation}

where $K_{\mathrm{eval}}$ is the number of test scenes (45 for nuScenes and 69 for Waymo) and $\mathrm{Cov}_k$ is the within-scene detection coverage defined in \cref{eq:scene_coverage_fraction}. 
Pooled detection coverage 
is reported as
\begin{equation}
\label{eq:pooled_coverage}
\mathrm{Cov}_{p}=
\frac{\sum_{k=K+1}^{K+K_{\mathrm{eval}}}n_k\,\mathrm{Cov}_k(\hat q)}
{\sum_{k=K+1}^{K+K_{\mathrm{eval}}}n_k}.
\end{equation}


\textbf{Prediction-region efficiency:} Efficiency measures the compactness of conformal prediction regions while satisfying the prescribed coverage requirement. The primary metric is the prediction-region area ratio (AR), defined as the ratio of the expanded bounding-box area to the original predicted bounding-box area

\begin{equation}
\label{eq:normalized_region_area}
AR_{k,i}=\frac{\operatorname{Area}\!\left(\widetilde B_{k,i}(\hat q)\right)} {\operatorname{Area}\!\left(\hat B_{k,i}\right)},
\end{equation} 

reported as the median prediction-region area ratio across all matched detections, enabling comparison between uniform and per-axis adaptive uncertainty scaling.


\subsection{Main Results}
\label{sec:main_results}

\begin{figure}[t]
\centering
\includegraphics[width=\linewidth]{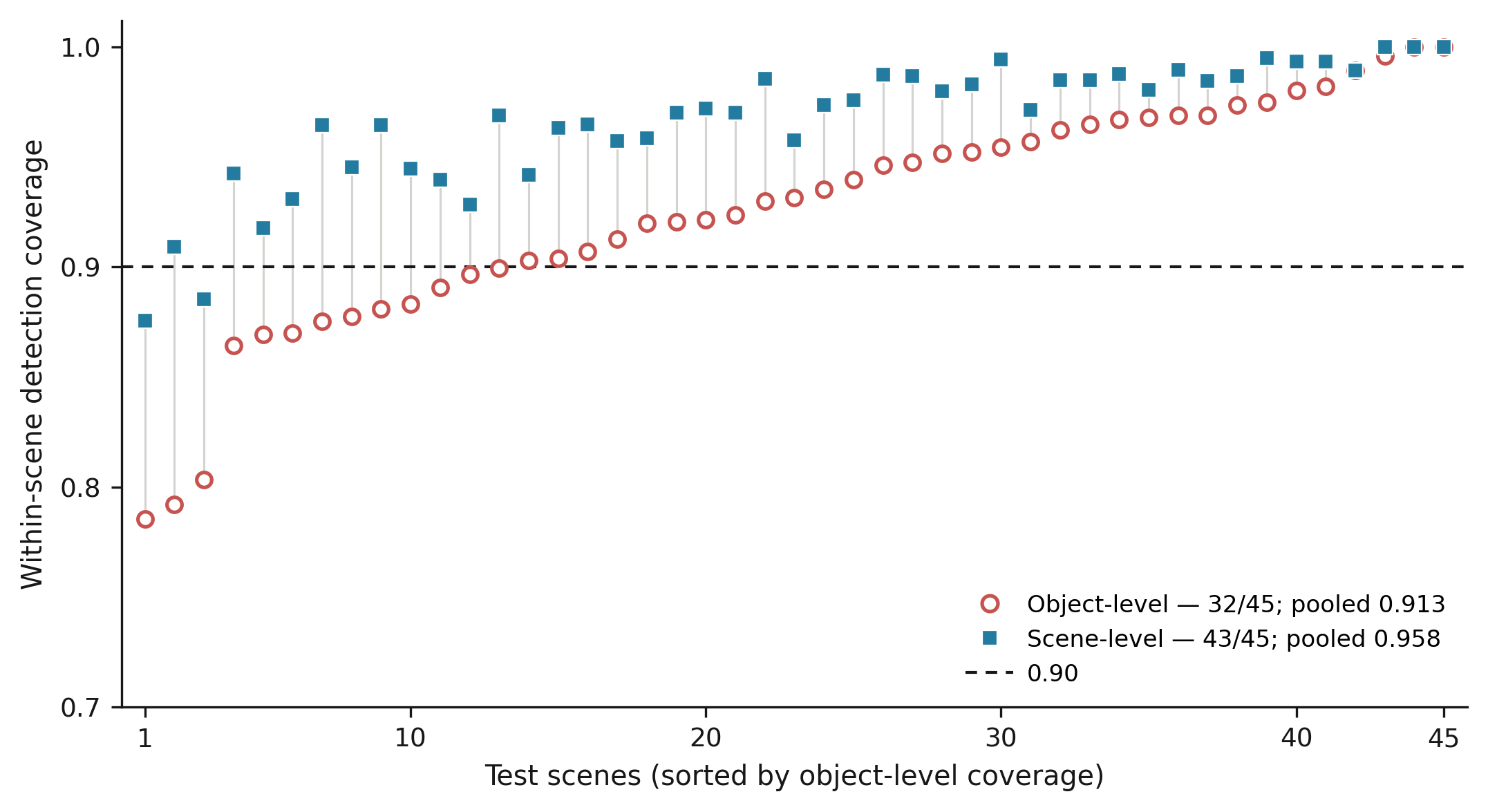}
\caption{\textbf{Within-scene detection coverage on nuScenes.} Object-level and proposed scene-level calibration are compared using BEVFusion with the same per-axis adaptive uncertainty scaling. The data points are sorted in ascending order of object-level coverage along the x-axis. 
The dashed line denotes the within-scene coverage target
($1-\beta=0.90$).}
\label{fig:object-level_vs_scene-level_coverage_adaptive}
\end{figure}

\paragraph {Scene-level validity:}\Cref{tab:calibration_comparison} shows the main results of the proposed method and the motivation for scene-level calibration. With per-axis adaptive scaling, object-level calibration reaches \ignore{90.6--90.9\%, repeated split numbers}91.1--91.7\% pooled detection coverage but achieves the required within-scene coverage in only \ignore{65.4--69.6\%}62.2--75.6\% of the nuScenes test scenes. \cref{fig:object-level_vs_scene-level_coverage_adaptive} illustrates this limitation for BEVFusion, where object-level calibration satisfies the target in 32 of 45 scenes, compared with 43 of 45 under scene-level calibration. On Waymo, object-level calibration achieves \ignore{89.8--90\%}89.9--90.7\% pooled detection coverage, with only \ignore{55.9--59.9\%}58.0--66.7\% of the test scenes satisfying the within-scene coverage requirement. This highlights the limitation of object-level calibration: achieving high pooled detection coverage across objects does not ensure that the required coverage is achieved within individual scenes.

Hierarchical conformal prediction (HCP) \cite{lee2023hierarchical} accounts for the grouped structure through a scene-weighted conformal quantile. Although HCP improves or matches SSR relative to  object-level calibration for all detectors on both datasets, it remains consistently below scene-level calibration, which directly targets the required within-scene coverage.

On nuScenes, scene-level calibration achieves \ignore{91.8--93\%}91.1--95.6\% SSR across the four detectors. On Waymo, the corresponding SSR reaches \ignore{90.1--90.7\%}92.8--94.2\%. The proposed method consistently improves SSR over object-level calibration on both datasets. However, the improvement in SSR is accompanied by an increase of \ignore{0.35--0.45}0.19--0.43 in median area ratio on nuScenes and \ignore{0.17--0.22}0.18--0.23 on Waymo, relative to object-level calibration. This increase reflects  that a larger expansion is required to accommodate difficult detections within scenes and satisfy the within-scene detection coverage requirement.

\paragraph{Prediction-region efficiency:} Having established the coverage benefits of scene-level calibration, the effect of uncertainty scaling on prediction-region efficiency is evaluated. \Cref{tab:scaling_comparison} compares no scaling, uniform scaling, and per-axis adaptive uncertainty scaling under scene-level calibration across both datasets. On nuScenes, per-axis adaptive scaling reduces median area ratio by \ignore{21.0--40.6\%}20.2--39.0\% compared with no scaling, while achieving \ignore{91.8--93.0\%}91.1--95.6\% SSR. On Waymo, the corresponding reduction is \ignore{26.1--45.1\%,}18.8--44.0\% with \ignore{90.1--90.7\%}92.8--94.2\% SSR. Per-axis adaptive scaling also yields smaller median area ratios than uniform scaling for every detector on both datasets. These results indicate that the per-axis adaptive uncertainty scaling improves efficiency by reducing prediction-region conservativeness while maintaining the scene-level validity.
Additional results from repeated data splits are provided in the supplementary material (Sec.~S5).
\begin{table}[t]
\centering
\caption{\textbf{Effect of uncertainty scaling under
scene-level calibration.}
}
\label{tab:scaling_comparison}

\setlength{\tabcolsep}{3pt}
\renewcommand{\arraystretch}{1.08}
\resizebox{\columnwidth}{!}
{%





\begin{tabular}{@{}llcccccc@{}}
\toprule
\multirow{2}{*}{Dataset}
& \multirow{2}{*}{Detector}
& \multicolumn{2}{c}{No scaling}
& \multicolumn{2}{c}{Uniform scaling}
& \multicolumn{2}{c}{Adaptive scaling} \\
\cmidrule(lr){3-4}
\cmidrule(lr){5-6}
\cmidrule(lr){7-8}
& & SSR (\%) & AR
  & SSR (\%) & AR
  & SSR (\%) & AR \\
\midrule

\multirow{4}{*}{nuScenes}
& BEVFusion
& 93.3 & 3.45
& 95.6 & 2.46
& 95.6 & \textbf{2.33} \\

& DeepInteraction
& 95.6 & 3.31
& 84.4 & 2.67
& 93.3 & \textbf{2.64} \\

& TransFusion-L
& 91.1 & 2.99
& 91.1 & 2.38
& 91.1 & \textbf{2.18} \\

& CenterPoint
& 95.6 & 4.23
& 95.6 & 2.69
& 95.6 & \textbf{2.58} \\

\midrule

\multirow{4}{*}{Waymo}
& BEVFusion
& 87.0 & 2.54 & 88.4 & 2.03
& 92.8 & \textbf{2.00} \\
& DeepInteraction
& 84.1 & 3.10 & 97.1 & 2.65
& 94.2 & \textbf{2.40} \\
& TransFusion-L
& 89.9 & 2.34 & 92.8 & 1.91
& 92.8 & \textbf{1.90} \\
& CenterPoint
& 91.3 & 4.27 & 94.2 & 2.55
& 92.8 & \textbf{2.39} \\

\bottomrule
\end{tabular}
}
\end{table}



\begin{figure*}[!t]
    \centering
    \begin{minipage}[t]{0.49\textwidth}
        \centering
        \includegraphics[width=\linewidth]
        {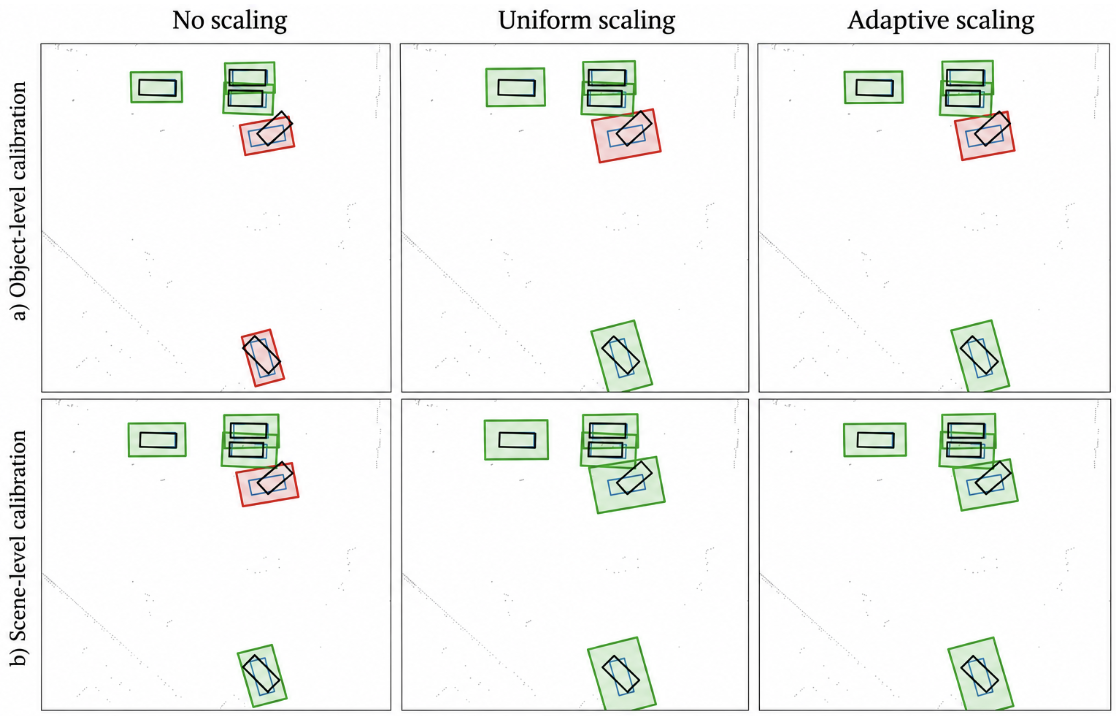}
        \par\small (a) Within-scene detection coverage $\geq 90\%$
    \end{minipage}
    \hfill
    \begin{minipage}[t]{0.49\textwidth}
        \centering
        \includegraphics[width=\linewidth]
        {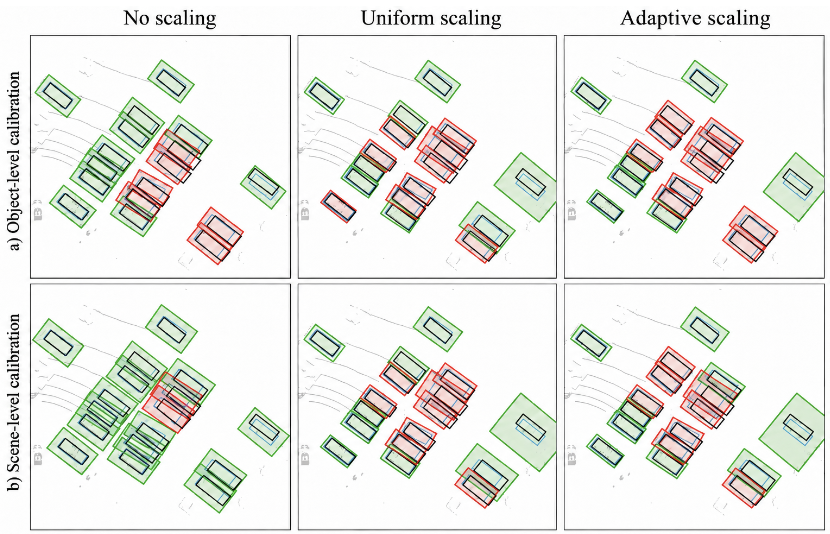}
        \par\small (b) Within-scene detection coverage $< 90\%$
    \end{minipage}

\caption{\textbf{Representative BEV frames from driving scenes on nuScenes.}
Comparison of object-level and scene-level calibration
under no scaling, uniform scaling, and per-axis adaptive
scaling:
(a) A scene achieving at least 90\% within-scene
detection coverage under the proposed method, where
scene-level adaptive scaling recovers coverage for
previously uncovered vehicles.
(b) A scene falling below 90\% within-scene detection
coverage, where adaptive scaling enlarges prediction
regions for distant vehicles, but some closely parked
vehicles remain uncovered.
Black boxes denote ground truth, blue boxes denote
predictions, and green and red regions
indicate successful and failed ground-truth containment,
respectively.}

    \label{fig:qualitative_nuscenes}
\end{figure*}

\subsection{Joint-Coverage Rule Ablation}
\label{sec:comparison}

The joint-coverage rule determines how the two directional residuals are combined to control joint coverage. Different rules yield different conformal thresholds and therefore different prediction-region sizes and empirical SSR. The maximum of the normalized directional residuals (max-score, \cref{eq:box_score}) is compared with Bonferroni \cite{de2022object} and max-rank \cite{timans2024adaptive,timans2023maxrank}. Bonferroni allocates error budgets $\alpha/2$ and $\beta/2$ to each direction, whereas max-rank combines per-axis ranks computed from a fixed development-set reference. All three rules use the same directional bounding-box residuals (\cref{eq:box_residuals}) and are compared under per-axis adaptive uncertainty scaling. Detailed implementations are provided in the
supplementary material (Sec.~S4).

\begin{table}[t]
\centering
\caption{\textbf{Comparison of joint-coverage rules under scene-level calibration.}
($\alpha=\beta=0.10$).
}
\label{tab:joint_rules_all}

\setlength{\tabcolsep}{3pt}
\renewcommand{\arraystretch}{1.08}


\resizebox{\columnwidth}{!}{%






\begin{tabular}{@{}llcccccc@{}}
\toprule
\multirow{2}{*}{Dataset}
& \multirow{2}{*}{Detector}
& \multicolumn{2}{c}{Bonferroni}
& \multicolumn{2}{c}{Max-rank}
& \multicolumn{2}{c}{Max-score} \\
\cmidrule(lr){3-4}
\cmidrule(lr){5-6}
\cmidrule(lr){7-8}
& & SSR (\%) & AR
  & SSR (\%) & AR
  & SSR (\%) & AR \\
\midrule

\multirow{4}{*}{nuScenes}
& BEVFusion
& 100.0 & 2.87
& 95.6 & 2.27
& 95.6 & 2.33 \\

& DeepInteraction
& 93.3 & 3.20
& 95.6 & 2.66
& 93.3 & 2.64 \\

& TransFusion-L
& 97.8 & 2.58
& 88.9 & 2.18
& 91.1 & 2.18 \\

& CenterPoint
& 100.0 & 3.38
& 95.6 & 2.56
& 95.6 & 2.58 \\

\midrule

\multirow{4}{*}{Waymo}
& BEVFusion
& 98.6 & 2.15 & 94.2 & 2.00 & 92.8 & 2.00 \\
& DeepInteraction
& 100.0 & 2.64 & 94.2 & 2.41 & 94.2 & 2.40 \\
& TransFusion-L
& 98.6 & 2.04 & 95.7 & 1.87 & 92.8 & 1.90 \\
& CenterPoint
& 98.6 & 2.63 & 88.4 & 2.33 & 92.8 & 2.39 \\
\bottomrule
\end{tabular}%
}

\end{table}
\Cref{tab:joint_rules_all} compares the  joint-coverage rules. Bonferroni is more conservative, generally achieving higher scene success at the cost of larger prediction regions. Max-rank and max-score achieve comparable prediction-region area ratios and SSR across both datasets. Max-rank can improve region efficiency when directional residual distributions differ, but per-axis adaptive uncertainty scaling may already reduce these differences, limiting the additional benefit of rank-based aggregation. Max-score is therefore adopted for its simplicity, comparable prediction-region efficiency, and consistent empirical SSR across both datasets.



Figure 3 illustrates representative frames from scenes where the proposed method achieves and fails to achieve the required 90\% within-scene detection coverage, highlighting how adaptive scaling under scene-level calibration recovers previously uncovered detections while some closely parked vehicles remain uncovered.
These examples highlight how scene-level calibration improves within-scene coverage and per-axis adaptive scaling enables detection-specific expansion margins, while illustrating remaining challenges in containing ground-truth boxes for closely parked vehicles.


\section{Conclusion}
\label{sec:conclusion}
This paper presents a post-hoc scene-level conformal calibration method for complete BEV bounding-box containment. By calibrating within-scene nonconformity quantiles across scenes, the framework provides a finite-sample guarantee that, with probability at least 90\%, at least 90\% of matched detections in a future scene are covered, under scene-level exchangeability. Learned longitudinal and lateral uncertainty scales improve prediction-region efficiency without modifying the underlying detectors. Validation across four frozen detectors on nuScenes and Waymo demonstrates improvements in SSR over object-level calibration and hierarchical conformal prediction, while per-axis adaptive uncertainty scaling consistently reduces the median prediction-region area ratio relative to unscaled calibration. These findings highlight the importance of aligning conformal guarantees with scene-level coverage requirements in autonomous driving perception. Future work could investigate robustness under distribution shifts and extend the framework to non-exchangeable driving conditions.

\clearpage

\section*{LLM Usage Statement}
OpenAI's ChatGPT was used to assist with proofreading, grammatical corrections, and improving the clarity and organization of the manuscript. Anthropic's Claude Code was used to assist with code implementation. The authors reviewed and verified the final content and retain full responsibility for the submitted work.
{
    \small
    \bibliographystyle{ieeenat_fullname}
    \bibliography{main}

@inproceedings{bai2022transfusion,
  title={Transfusion: Robust lidar-camera fusion for 3d object detection with transformers},
  author={Bai, Xuyang and Hu, Zeyu and Zhu, Xinge and Huang, Qingqiu and Chen, Yilun and Fu, Hongbo and Tai, Chiew-Lan},
  booktitle={Proceedings of the IEEE/CVF conference on computer vision and pattern recognition},
  pages={1090--1099},
  year={2022}
}

@inproceedings{liu2023bevfusion,
  title={Bevfusion: Multi-task multi-sensor fusion with unified bird's-eye view representation},
  author={Liu, Zhijian and Tang, Haotian and Amini, Alexander and Yang, Xinyu and Mao, Huizi and Rus, Daniela L and Han, Song},
  booktitle={2023 IEEE international conference on robotics and automation (ICRA)},
  pages={2774--2781},
  year={2023},
  organization={ieee}
}

@inproceedings{caesar2020nuscenes,
  title={nuscenes: A multimodal dataset for autonomous driving},
  author={Caesar, Holger and Bankiti, Varun and Lang, Alex H and Vora, Sourabh and Liong, Venice Erin and Xu, Qiang and Krishnan, Anush and Pan, Yu and Baldan, Giancarlo and Beijbom, Oscar},
  booktitle={2020 IEEE/CVF conference on computer vision and pattern recognition (CVPR)},
  pages={11618--11628},
  year={2020},
  organization={IEEE}
}

@inproceedings{timans2024adaptive,
  title={Adaptive bounding box uncertainties via two-step conformal prediction},
  author={Timans, Alexander and Straehle, Christoph-Nikolas and Sakmann, Kaspar and Nalisnick, Eric},
  booktitle={European Conference on Computer Vision},
  pages={363--398},
  year={2024},
  organization={Springer}
}

@inproceedings{andeol2023confident,
  title={Confident object detection via conformal prediction and conformal risk control: an application to railway signaling},
  author={And{\'e}ol, L{\'e}o and Fel, Thomas and De Grancey, Florence and Mossina, Luca},
  booktitle={Conformal and Probabilistic Prediction with Applications},
  pages={36--55},
  year={2023},
  organization={PMLR}
}

@inproceedings{de2022object,
  title={Object detection with probabilistic guarantees: A conformal prediction approach},
  author={De Grancey, Florence and Adam, Jean-Luc and Alecu, Lucian and Gerchinovitz, S{\'e}bastien and Mamalet, Franck and Vigouroux, David},
  booktitle={International Conference on Computer Safety, Reliability, and Security},
  pages={316--329},
  year={2022},
  organization={Springer}
}

@inproceedings{sun2020waymo,
  title={Scalability in perception for autonomous driving: Waymo open dataset},
  author={Sun, Pei and Kretzschmar, Henrik and Dotiwalla, Xerxes and Chouard, Aurelien and Patnaik, Vijaysai and Tsui, Paul and Guo, James and Zhou, Yin and Chai, Yuning and Caine, Benjamin and others},
  booktitle={2020 IEEE/CVF Conference on Computer Vision and Pattern Recognition (CVPR)},
  pages={2443--2451},
  year={2020},
  organization={IEEE}
}

@inproceedings{yin2021center,
  title={Center-based 3d object detection and tracking},
  author={Yin, Tianwei and Zhou, Xingyi and Krahenbuhl, Philipp},
  booktitle={Proceedings of the IEEE/CVF conference on computer vision and pattern recognition},
  pages={11784--11793},
  year={2021}
}

@inproceedings{he2019bounding,
  title={Bounding box regression with uncertainty for accurate object detection},
  author={He, Yihui and Zhu, Chenchen and Wang, Jianren and Savvides, Marios and Zhang, Xiangyu},
  booktitle={2019 IEEE/CVF Conference on Computer Vision and Pattern Recognition (CVPR)},
  pages={2883--2892},
  year={2019},
  organization={IEEE}
}

@inproceedings{choi2019gaussianyolov3,
  title={Gaussian yolov3: An accurate and fast object detector using localization uncertainty for autonomous driving},
  author={Choi, Jiwoong and Chun, Dayoung and Kim, Hyun and Lee, Hyuk-Jae},
  booktitle={2019 IEEE/CVF International Conference on Computer Vision (ICCV)},
  pages={502--511},
  year={2019},
  organization={IEEE}
}

@inproceedings{meyer2019lasernet,
  title={Lasernet: An efficient probabilistic 3d object detector for autonomous driving},
  author={Meyer, Gregory P and Laddha, Ankit and Kee, Eric and Vallespi-Gonzalez, Carlos and Wellington, Carl K},
  booktitle={2019 IEEE/CVF Conference on Computer Vision and Pattern Recognition (CVPR)},
  pages={12669--12678},
  year={2019},
  organization={IEEE}
}

@inproceedings{wang2020train,
  title={Train in germany, test in the usa: Making 3d object detectors generalize},
  author={Wang, Yan and Chen, Xiangyu and You, Yurong and Li, Li Erran and Hariharan, Bharath and Campbell, Mark and Weinberger, Kilian Q and Chao, Wei-Lun},
  booktitle={2020 IEEE/CVF Conference on Computer Vision and Pattern Recognition (CVPR)},
  pages={11710--11720},
  year={2020},
  organization={IEEE}
}

@inproceedings{dong2023benchmarking,
  title={Benchmarking robustness of 3D object detection to common corruptions in autonomous driving},
  author={Dong, Yinpeng and Kang, Caixin and Zhang, Jinlai and Zhu, Zijian and Wang, Yikai and Yang, Xiao and Su, Hang and Wei, Xingxing and Zhu, Jun},
  booktitle={2023 IEEE/CVF Conference on Computer Vision and Pattern Recognition (CVPR)},
  pages={1022--1032},
  year={2023},
  organization={IEEE}
}

@inproceedings{kuppers2020multivariate,
  title={Multivariate confidence calibration for object detection},
  author={K{\"u}ppers, Fabian and Kronenberger, Jan and Shantia, Amirhossein and Haselhoff, Anselm},
  booktitle={2020 IEEE/CVF Conference on Computer Vision and Pattern Recognition Workshops (CVPRW)},
  pages={1322--1330},
  year={2020},
  organization={IEEE}
}

@inproceedings{miller2018dropout,
  title={Dropout sampling for robust object detection in open-set conditions},
  author={Miller, Dimity and Nicholson, Lachlan and Dayoub, Feras and S{\"u}nderhauf, Niko},
  booktitle={2018 IEEE international conference on robotics and automation (ICRA)},
  pages={3243--3249},
  year={2018},
  organization={IEEE}
}

@inproceedings{feng2019heteroscedastic,
  title={Leveraging heteroscedastic aleatoric uncertainties for robust real-time lidar 3d object detection},
  author={Feng, Di and Rosenbaum, Lars and Timm, Fabian and Dietmayer, Klaus},
  booktitle={2019 IEEE Intelligent Vehicles Symposium (IV)},
  pages={1280--1287},
  year={2019},
  organization={IEEE}
}

@article{lakshminarayanan2017ensembles,
  title={Simple and scalable predictive uncertainty estimation using deep ensembles},
  author={Lakshminarayanan, Balaji and Pritzel, Alexander and Blundell, Charles},
  journal={Advances in neural information processing systems},
  volume={30},
  year={2017}
}

@article{kendall2017uncertainties,
  title={What uncertainties do we need in bayesian deep learning for computer vision?},
  author={Kendall, Alex and Gal, Yarin},
  journal={Advances in neural information processing systems},
  volume={30},
  year={2017}
}

@article{harakeh2021estimating,
  title={Estimating and evaluating regression predictive uncertainty in deep object detectors},
  author={Harakeh, Ali and Waslander, Steven L},
  journal={arXiv preprint arXiv:2101.05036},
  year={2021}
}

@inproceedings{guo2017calibration,
  title={On calibration of modern neural networks},
  author={Guo, Chuan and Pleiss, Geoff and Sun, Yu and Weinberger, Kilian Q},
  booktitle={International conference on machine learning},
  pages={1321--1330},
  year={2017},
  organization={PMLR}
}

@inproceedings{papadopoulos2008normalized,
  title={Normalized nonconformity measures for regression conformal prediction},
  author={Papadopoulos, Harris and Gammerman, Alex and Vovk, Volodya},
  booktitle={Proceedings of the IASTED international conference on artificial intelligence and applications (AIA 2008)},
  pages={64--69},
  year={2008}
}

@article{romano2019conformalized,
  title={Conformalized quantile regression},
  author={Romano, Yaniv and Patterson, Evan and Candes, Emmanuel},
  journal={Advances in neural information processing systems},
  volume={32},
  year={2019}
}

@article{timans2023maxrank,
  title={Max-rank: Efficient multiple testing for conformal prediction},
  author={Timans, Alexander and Straehle, Christoph-Nikolas and Sakmann, Kaspar and Naesseth, Christian A and Nalisnick, Eric},
  journal={arXiv preprint arXiv:2311.10900},
  year={2023}
}

@InProceedings{beemelmanns2026query2uncertainty,
    author    = {Beemelmanns, Till and Nekrasov, Alexey and Vilceanu, Stefan and Steinhaus, Jonas and Woopen, Timo and Leibe, Bastian and Eckstein, Lutz},
    title     = {Query2Uncertainty: Robust Uncertainty Quantification and Calibration for 3D Object Detection under Distribution Shift},
    booktitle = {Proceedings of the IEEE/CVF Conference on Computer Vision and Pattern Recognition (CVPR)},
    month     = {June},
    year      = {2026},
    pages     = {4677-4686}
}

@article{riedlinger2025lmd,
  title={Lmd: Light-weight prediction quality estimation for object detection in lidar point clouds},
  author={Riedlinger, Tobias and Schubert, Marius and Penquitt, Sarina and Kezmann, Jan-Marcel and Colling, Pascal and Kahl, Karsten and Roese-Koerner, Lutz and Arnold, Michael and Zimmermann, Urs and Rottmann, Matthias},
  journal={International Journal of Computer Vision},
  volume={133},
  number={7},
  pages={4349--4365},
  year={2025},
  publisher={Springer}
}

@misc{zhang2026mcglm,
      title={Instance-Level Post Hoc Uncertainty Quantification in Object Detection}, 
      author={Chongzhe Zhang and Zifan Zeng and Qunli Zhang and Feng Liu and Zheng Hu},
      year={2026},
      eprint={2606.04656},
      archivePrefix={arXiv},
      primaryClass={cs.CV},
      url={https://arxiv.org/abs/2606.04656}, 
}

@inproceedings{ries2026probabilistic,
title={Probabilistic Object Detection with Conformal Prediction},
author={Christopher Ries and Moussa Kassem Sbeyti and Nicolas Bianco and Nadja Klein},
booktitle={Proceedings of the Fifteenth Symposium on Conformal and Probabilistic Prediction with Applications},
series={Proceedings of Machine Learning Research},
publisher={PMLR},
volume={329},
pages={916--936},
year={2026},
}

@article{dunn2023hierarchical,
  title={Distribution-free prediction sets for two-layer hierarchical models},
  author={Dunn, Robin and Wasserman, Larry and Ramdas, Aaditya},
  journal={Journal of the American Statistical Association},
  volume={118},
  number={544},
  pages={2491--2502},
  year={2023},
  publisher={Taylor \& Francis}
}

@article{lee2023hierarchical,
  title={Distribution-free inference with hierarchical data},
  author={Lee, Yonghoon and Barber, Rina and Willett, Rebecca},
  journal={ACM Journal of Data Science},
  year={2023},
  publisher={ACM, New York, NY}
}

@book{vovk2005algorithmic,
  title={Algorithmic learning in a random world},
  author={Vovk, Vladimir and Gammerman, Alexander and Shafer, Glenn},
  year={2005},
  publisher={Springer}
}

@article{friedman2001greedy,
  title={Greedy function approximation: a gradient boosting machine},
  author={Friedman, Jerome H},
  journal={Annals of statistics},
  pages={1189--1232},
  year={2001},
  publisher={JSTOR}
}

@article{koenker1978regression,
  title={Regression quantiles},
  author={Koenker, Roger and Bassett Jr, Gilbert},
  journal={Econometrica: journal of the Econometric Society},
  pages={33--50},
  year={1978},
  publisher={JSTOR}
}

@article{duchi2025predictive,
  title={Predictive inference in multi-environment scenarios},
  author={Duchi, John C and Gupta, Suyash and Jiang, Kuanhao and Sur, Pragya},
  journal={Statistical Science},
  volume={40},
  number={3},
  pages={392--416},
  year={2025},
  publisher={Institute of Mathematical Statistics}
}

@article{yang2022deepinteraction,
  title={Deepinteraction: 3d object detection via modality interaction},
  author={Yang, Zeyu and Chen, Jiaqi and Miao, Zhenwei and Li, Wei and Zhu, Xiatian and Zhang, Li},
  journal={Advances in Neural Information Processing Systems},
  volume={35},
  pages={1992--2005},
  year={2022}
}

@inproceedings{angelopoulos2024conformal,
 author = {Angelopoulos, Anastasios and Bates, Stephen and Fisch, Adam and Lei, Lihua and Schuster, Tal},
 booktitle = {International Conference on Learning Representations},
 editor = {B. Kim and Y. Yue and S. Chaudhuri and K. Fragkiadaki and M. Khan and Y. Sun},
 pages = {55198--55218},
 title = {Conformal Risk Control},
 url = {https://proceedings.iclr.cc/paper_files/paper/2024/file/f3549ef9b5ff520a7e41ff3cc306ab2b-Paper-Conference.pdf},
 volume = {2024},
 year = {2024}
}

@article{steinwart2011estimating,
   title={Estimating conditional quantiles with the help of the pinball loss},
   volume={17},
   ISSN={1350-7265},
   url={http://dx.doi.org/10.3150/10-BEJ267},
   DOI={10.3150/10-bej267},
   number={1},
   journal={Bernoulli},
   publisher={Bernoulli Society for Mathematical Statistics and Probability},
   author={Steinwart, Ingo and Christmann, Andreas},
   year={2011},
   month=Feb, pages={211–225} }
}


\clearpage
\onecolumn

\begin{center}
    {\Large\bfseries Supplementary Material}
\end{center}

\makeatletter
\setlength{\@fptop}{0pt}
\setlength{\@dblfptop}{0pt}
\makeatother

\setcounter{section}{0}
\setcounter{subsection}{0}
\setcounter{figure}{0}
\setcounter{table}{0}
\setcounter{equation}{0}
\setcounter{algorithm}{0}
\setcounter{proposition}{0}

\renewcommand{\thesection}{S\arabic{section}}
\renewcommand{\thesubsection}{\thesection.\arabic{subsection}}
\renewcommand{\thefigure}{S\arabic{figure}}
\renewcommand{\thetable}{\Roman{table}}
\renewcommand{\theequation}{\Roman{equation}}
\renewcommand{\thealgorithm}{S\arabic{algorithm}}
\renewcommand{\theproposition}{S\arabic{proposition}}

\renewcommand{\theHsection}{supp.\arabic{section}}
\renewcommand{\theHsubsection}{\theHsection.\arabic{subsection}}
\renewcommand{\theHfigure}{supp.\arabic{figure}}
\renewcommand{\theHtable}{supp.\arabic{table}}
\renewcommand{\theHequation}{supp.\arabic{equation}}
\renewcommand{\theHalgorithm}{supp.\arabic{algorithm}}
\providecommand{\theHproposition}{}
\renewcommand{\theHproposition}{supp.\arabic{proposition}}


\section{Additional Theoretical Details}
\label{supp:theory}

This section collects the complete procedure in Algorithm~\ref{alg:supp_full} and proves the
finite-sample scene-level coverage guarantee stated in the main paper
(Proposition~\ref{prop:supp_coverage}). The dataset splits and detectors are described in
Sec.~\ref{supp:adaptation}, and the inference-time features and the uncertainty scale estimation in
Sec.~\ref{supp:scaling}.

\subsection{Complete algorithm}
\label{supp:algorithm}

For a predicted BEV bounding box
$\hat B=(\hat{\mathbf p},\hat\ell,\hat w,\hat\psi)$ and its matched ground-truth BEV bounding box $B$
with corners $\{\mathbf c_r\}_{r=1}^{4}$, the directional bounding-box residuals are
\begin{equation}
  d^a(\hat B,B)=\max_{r=1,\ldots,4}\bigl|\langle\mathbf c_r-\hat{\mathbf p},\mathbf e_a\rangle\bigr|-h_a,
  \qquad a\in\{\mathrm{lon},\mathrm{lat}\},
  \label{eq:supp_residual}
\end{equation}
where $h_{\mathrm{lon}}=\hat\ell/2$ and $h_{\mathrm{lat}}=\hat w/2$ are the predicted
half-extents and $\mathbf e_a$ denotes the unit vector along the corresponding predicted bounding-box
axis, as defined in the main paper. With the lower bound $\epsilon_a$ determined on $D_{\mathrm{dev}}$, the per-axis
adaptive uncertainty scales are $\hat u^a(X)=\max\{g^a(X),\epsilon_a\}$. The box-containment
nonconformity score and the expanded bounding box are
\begin{align}
  s(X,\hat B,B)&=\max\left\{0,\,\frac{d^{\mathrm{lon}}(\hat B,B)}{\hat u^{\mathrm{lon}}(X)},\,
  \frac{d^{\mathrm{lat}}(\hat B,B)}{\hat u^{\mathrm{lat}}(X)}\right\},
  \label{eq:supp_score}\\
  \widetilde B_q(X,\hat B)&=\operatorname{Rect}\left(\hat{\mathbf p},\,
  \hat\ell+2q\hat u^{\mathrm{lon}}(X),\,\hat w+2q\hat u^{\mathrm{lat}}(X),\,\hat\psi\right),
  \qquad q\ge0 .
  \label{eq:supp_expanded}
\end{align}
Calibration scene $k\in\{1,\dots,K\}$ of $D_{\mathrm{cal}}$ contains $n_k\ge1$ matched detections
with scores $s_{k,i}=s(X_{k,i},\hat B_{k,i},B_{k,i})$ and conformal prediction regions
$\widetilde B_{k,i}(q)=\widetilde B_q(X_{k,i},\hat B_{k,i})$. Its within-scene detection coverage is
\begin{equation}
  \operatorname{Cov}_k(q)=\frac{1}{n_k}\sum_{i=1}^{n_k}
  \mathbbm{1}\!\left[B_{k,i}\subseteq\widetilde B_{k,i}(q)\right].
  \label{eq:supp_cov}
\end{equation}

\begin{algorithm}[H]
\caption{Scene-level conformal prediction regions for BEV bounding boxes.}
\label{alg:supp_full}
\begin{algorithmic}[1]
\Require frozen detector; scene-disjoint sets $D_{\mathrm{dev}}$ and $D_{\mathrm{cal}}$
  ($K$ scenes); levels $\alpha,\beta\in(0,1)$; $\tau=1-\beta$; $\epsilon_{\min}>0$
\Ensure conformal threshold $\hat q$; conformal prediction regions for the detections of a new scene
\Statex \textbf{Development stage} \hfill $\triangleright$ $D_{\mathrm{dev}}$ only
\State Run the detector on $D_{\mathrm{dev}}$, match detections to ground truth, and compute
  $d^{\mathrm{lon}}(\hat B,B)$ and $d^{\mathrm{lat}}(\hat B,B)$ by Eq.~\eqref{eq:supp_residual}
\State Select the inference-time feature vector $X$ (Sec.~\ref{supp:scaling})
\State For each $a\in\{\mathrm{lon},\mathrm{lat}\}$, fit the quantile regressor $g^a(X)$ with pinball
  loss at level $\tau$
\State Compute $\epsilon_a=\max\{\epsilon_{\min},Q_{0.01}(\{g^a(X):X\in\mathcal X_{\mathrm{dev}}\})\}$
  and set $\hat u^a(X)=\max\{g^a(X),\epsilon_a\}$; keep the feature definitions,  $X$, $g^a$ and $\epsilon_a$ fixed hereafter
\Statex \textbf{Calibration stage} \hfill $\triangleright$ $D_{\mathrm{cal}}$ only; nothing is refitted
\For{$k=1,\dots,K$}
  \State Run the detector on scene $k$, match, and compute $s_{k,i}$ by Eq.~\eqref{eq:supp_score},
    $i=1,\dots,n_k$
  \State $T_k\gets s_{k,(\lceil(1-\beta)n_k\rceil)}$
    \Comment{scene-level nonconformity score}
\EndFor
\State $r\gets\lceil(K+1)(1-\alpha)\rceil$;\;
  $\hat q\gets T_{(r)}$ if $r\le K$, otherwise $\hat q\gets+\infty$
  \Comment{conformal threshold}
\Statex \textbf{Inference stage} \hfill $\triangleright$ new scene $K+1$, no ground truth
\For{each predicted BEV bounding box $\hat B_{K+1,i}$}
  \State Compute $X_{K+1,i}$ from the detector predictions and sensor information, and
    $\hat u^{\mathrm{lon}}(X_{K+1,i})$, $\hat u^{\mathrm{lat}}(X_{K+1,i})$
  \State Output $\widetilde B_{K+1,i}(\hat q)$ by Eq.~\eqref{eq:supp_expanded}
\EndFor
\end{algorithmic}
\end{algorithm}

\subsection{Coverage guarantee}
\label{supp:guarantee}

Let $S_k$ denote all quantities of scene $k$: the number of matched detections $n_k$ and the triples
$(X_{k,i},\hat B_{k,i},B_{k,i})$, $i=1,\dots,n_k$. The new scene is indexed by $K+1$.

\begin{proposition}[Scene-level coverage]
\label{prop:supp_coverage}
Assume:
\begin{enumerate}[label=(A\arabic*),leftmargin=*,nosep]
 \item scene-level exchangeability: $S_1,\dots,S_K,S_{K+1}$
are exchangeable, with $n_k\ge1$ for all $k=1,\dots,K+1$;
  \item the detector is frozen, while the inference-time feature definitions, $X$, $g^a(X)$ and $\epsilon_a$ are fixed using
    $D_{\mathrm{dev}}$ only, independently of the calibration and new scenes;
  \item $\epsilon_{\min}>0$.
\end{enumerate}
Then the conformal threshold $\hat q$ of Algorithm~\ref{alg:supp_full} satisfies
\begin{equation}
  \mathbb P\!\left[\operatorname{Cov}_{K+1}(\hat q)\ge1-\beta\right]\;\ge\;1-\alpha .
  \label{eq:supp_guarantee}
\end{equation}
If, in addition, ties among $T_1,\dots,T_{K+1}$ occur with probability zero, the left-hand side is at
most $1-\alpha+1/(K+1)$.
\end{proposition}

\begin{proof}
\emph{Step 1: Box-containment score.}
By (A3), $\hat u^a(X)\ge\epsilon_a\ge\epsilon_{\min}>0$, so Eq.~\eqref{eq:supp_score} is well
defined. Fix $q\ge0$. The expanded bounding box $\widetilde B_q(X,\hat B)$ is the set of points
$\mathbf x$ with $|\langle\mathbf x-\hat{\mathbf p},\mathbf e_a\rangle|\le h_a+q\hat u^a(X)$ for both
$a\in\{\mathrm{lon},\mathrm{lat}\}$. It is convex, and $B$ is the convex hull of its corners, so
$B\subseteq\widetilde B_q(X,\hat B)$ if and only if every corner $\mathbf c_r$ lies in
$\widetilde B_q(X,\hat B)$. Taking the maximum over $r$ in Eq.~\eqref{eq:supp_residual}, this holds if
and only if $d^a(\hat B,B)\le q\hat u^a(X)$ for both directions. Dividing by $\hat u^a(X)>0$, and
noting that the zero term in Eq.~\eqref{eq:supp_score} satisfies $0\le q$,
\begin{equation}
  s(X,\hat B,B)\le q\iff B\subseteq\widetilde B_q(X,\hat B),
  \qquad
  \operatorname{Cov}_k(q)=\frac{1}{n_k}\bigl|\{i:s_{k,i}\le q\}\bigr| .
  \label{eq:supp_containment}
\end{equation}
All scores are nonnegative, so $T_k\ge0$ and $\hat q\ge0$, and Eq.~\eqref{eq:supp_containment}
applies at $q=\hat q$.

\emph{Step 2: Within-scene statement.}
Let $m_k=\lceil(1-\beta)n_k\rceil$. The $m_k$-th smallest score satisfies $T_k=s_{k,(m_k)}\le q$
if and only if at least $m_k$ scores of scene $k$ are at most $q$. By
Eq.~\eqref{eq:supp_containment}, this is $n_k\operatorname{Cov}_k(q)\ge m_k$. Since
$n_k\operatorname{Cov}_k(q)$ is an integer, this is equivalent to
$n_k\operatorname{Cov}_k(q)\ge(1-\beta)n_k$. Hence, for every scene $k$ and every $q\ge0$,
\begin{equation}
  T_k\le q\iff\operatorname{Cov}_k(q)\ge1-\beta .
  \label{eq:supp_inner}
\end{equation}
This step is deterministic. It requires no exchangeability or independence among the detections
within a scene, which may be correlated across consecutive frames, and $n_k$ may differ between
scenes.

\emph{Step 3: Across-scene statement.}
By (A2), $T_k=\varphi(S_k)$ for a single function $\varphi$ fixed independently of the calibration
scenes and the new scene. By (A1), $T_1,\dots,T_{K+1}$ are therefore exchangeable. If $r>K$, then
$\hat q=+\infty$, every conformal prediction region contains its ground-truth BEV bounding box, and
Eq.~\eqref{eq:supp_guarantee} holds trivially. Otherwise, let $\rho$ be the rank of $T_{K+1}$ among
$T_1,\dots,T_{K+1}$, with ties broken uniformly at random. By exchangeability, $\rho$ is uniform on
$\{1,\dots,K+1\}$. If $\rho\le r$, at most $r-1$ calibration scores are ranked below $T_{K+1}$, so the
$r$-th smallest calibration score satisfies $\hat q=T_{(r)}\ge T_{K+1}$. Therefore
\begin{equation}
  \mathbb P\!\left[T_{K+1}\le\hat q\right]\;\ge\;\mathbb P[\rho\le r]
  \;=\;\frac{\lceil(K+1)(1-\alpha)\rceil}{K+1}\;\ge\;1-\alpha .
  \label{eq:supp_outer}
\end{equation}
Without ties, $T_{K+1}\le\hat q$ holds exactly when $\rho\le r$, so the probability equals
$r/(K+1)<1-\alpha+1/(K+1)$.

\emph{Conclusion.} Applying Eq.~\eqref{eq:supp_inner} to scene $K+1$ at $q=\hat q$ gives
$\{T_{K+1}\le\hat q\}=\{\operatorname{Cov}_{K+1}(\hat q)\ge1-\beta\}$, and
Eq.~\eqref{eq:supp_outer} bounds its probability.
\end{proof}

With $K=45$ calibration scenes and $\alpha=0.10$, $r=42$,
yielding a finite-sample coverage lower bound of
$42/46\approx0.913$. A finite conformal threshold requires $r\le K$, i.e.,~$\alpha\ge1/(K+1)$.

\section{Detector and Dataset Adaptation}
\label{supp:adaptation}
\subsection{Detector configurations}
\label{sec:supp_detector_configs}

All four detectors use their public nuScenes-trained checkpoints, with
frozen weights. Table~\ref{tab:supp_detectors} specifies the native camera
inputs and LiDAR sweep configurations. All detectors use a BEV region of
$\pm54$\,m along both horizontal axes and a voxel size of $0.075$\,m.
The most recent LiDAR sweeps are selected deterministically rather than
randomly. Predictions with confidence below $0.05$ are discarded. CenterPoint's released configuration already applies a confidence threshold of $0.10$ within its detection head. This threshold is retained, so the
subsequent $0.05$ threshold does not remove any additional CenterPoint
predictions.

\subsection{Dataset details}
\label{sec:supp_datasets_stat}

For nuScenes, all 150 scenes of the official validation split are used.
Each scene lasts approximately 20\,s, with annotated keyframes available at
2\,Hz. For Waymo, all 202 segments of the validation split are used. Since
Waymo records sensor data at 10\,Hz, every fifth frame is selected as a
keyframe to obtain the same 2\,Hz evaluation frequency as nuScenes. The
intermediate frames are available for LiDAR sweep aggregation. Table~
\ref{tab:supp_datasets_stats} summarizes the two datasets and the fixed-split statistics.

For the fixed-split validation, each dataset is randomly partitioned at the scene level into the development,
calibration and test sets, denoted by $D_{\mathrm{dev}}$, $D_{\mathrm{cal}}$
and $D_{\mathrm{test}}$, respectively. All detections from the same scene
belong to the same set, so correlated detections within a scene are not
distributed across the three sets. The fixed split used for the main
results was established before calibration and test computation. The
repeated-split analysis uses different scene-level partitions with the same
set sizes. Table~\ref{tab:supp_matched_counts} reports the
corresponding counts of matched detections used for uncertainty-scale
estimation, conformal calibration and evaluation, respectively. The
matched-detection counts vary across detectors because each detector produces its
own matches. For each detector, $n_{\mathrm{dev}}$,
$n_{\mathrm{cal}}$, and $n_{\mathrm{test}}$
denote the total numbers of matched detections
in the respective splits. Scenes without matched
detections are excluded from the respective conformal calibration or SSR
computation. On Waymo, one test scene contains no matched detection for any
detector, so 69 of the 70 test scenes are evaluated in the main results (\Cref{tab:calibration_comparison}). The repeated-split experiments use different partitions with
the same nominal scene counts; their keyframe and matched-detection counts
may differ from those reported here.

\begin{table*}[t]
\centering
\scriptsize
\setlength{\tabcolsep}{5pt}
\caption{nuScenes configurations of the four frozen detectors.
All detectors use public pretrained nuScenes checkpoints. The number of
previous LiDAR sweeps excludes the current keyframe.}
\label{tab:supp_detectors}
\begin{tabular}{@{}ll l c c@{}}
\toprule
Detector & Modality & Detection head & Camera input (H $\times$ W) & Previous LiDAR sweeps \\
\midrule
BEVFusion~\cite{liu2023bevfusion}
 & Camera + LiDAR & Query-based & 6 views ($256\times704$) & 9 \\
DeepInteraction~\cite{yang2022deepinteraction}
 & Camera + LiDAR & Query-based & 6 views ($448\times800$) & 10 \\
TransFusion-L~\cite{bai2022transfusion}
 & LiDAR & Query-based & -- & 9 \\
CenterPoint~\cite{yin2021center}
 & LiDAR & Heatmap-based & -- & 9 \\
\bottomrule
\end{tabular}
\end{table*}

\begin{table*}[t]
\centering
\scriptsize
\setlength{\tabcolsep}{4pt}
\caption{Validation-set statistics and the
fixed-split data partition used to obtain the main results (\Cref{sec:main_results}). The first block reports totals over the entire validation set.}
\label{tab:supp_datasets_stats}
\begin{tabular}{@{}lcc@{}}
\toprule
 & nuScenes & Waymo \\
\midrule
Scenes                         & 150 & 202 \\
Keyframes (2\,Hz)               & 6,019 & 8,069 \\
Ground-truth class             & car & vehicle \\
Ground-truth boxes             & 80,004 & 175,151$^{\dagger}$ \\
\midrule
Scenes ($D_{\mathrm{dev}}$)     & 60 & 62 \\
Scenes ($D_{\mathrm{cal}}$)     & 45 & 70 \\
Scenes ($D_{\mathrm{test}}$)    & 45 & 70 \\
\midrule
Keyframes ($D_{\mathrm{dev}}$)  & 2,410 & 2,478 \\
Keyframes ($D_{\mathrm{cal}}$)  & 1,798 & 2,794 \\
Keyframes ($D_{\mathrm{test}}$) & 1,811 & 2,797 \\
\bottomrule
\end{tabular}

\smallskip
{\footnotesize $^{\dagger}$After the Waymo ground-truth eligibility and
evaluation-region restrictions described in Section~\ref{sec:supp_eval}.}
\end{table*}

\begin{table*}[t]
\centering
\scriptsize
\setlength{\tabcolsep}{4pt}
\caption{Number of matched detections per detector in $D_{\mathrm{dev}}$,
$D_{\mathrm{cal}}$ and $D_{\mathrm{test}}$ of the fixed-split scene-level
partition used for the main-paper results.}
\label{tab:supp_matched_counts}
\begin{tabular}{@{}l rrr rrr@{}}
\toprule
 & \multicolumn{3}{c}{nuScenes} & \multicolumn{3}{c}{Waymo} \\
\cmidrule(lr){2-4}\cmidrule(lr){5-7}
Detector & $n_{\mathrm{dev}}$ & $n_{\mathrm{cal}}$ & $n_{\mathrm{test}}$ & $n_{\mathrm{dev}}$ & $n_{\mathrm{cal}}$ & $n_{\mathrm{test}}$  \\
\midrule
BEVFusion       & 22,958 & 16,148 & 16,600 & 42,566 & 46,714 & 44,014 \\
DeepInteraction & 21,324 & 15,118 & 15,546 & 35,572 & 38,389 & 36,112 \\
TransFusion-L   & 22,205 & 15,780 & 16,150 & 40,937 & 45,071 & 42,498 \\
CenterPoint     & 24,079 & 17,136 & 17,395 & 46,246 & 51,535 & 48,970 \\
\bottomrule
\end{tabular}
\end{table*}

\subsection{Waymo input adaptation}
\label{sec:supp_waymo}

The Waymo sensor inputs are adapted to the native nuScenes input configurations without modifying the detector weights. 

\paragraph{LiDAR adaptation.}
First-return points from the top LiDAR are converted to the nuScenes point
format and LiDAR coordinate convention. 
The input-frame origin is placed 0.44\,m below
the top LiDAR, which raises all point heights
by 0.44\,m, so that the ground lies at the same
height relative to the sensor as in nuScenes. Intensity values
$I$ are mapped to $[0,255]$ using $255\tanh(I)$. The four preceding LiDAR
sweeps are motion-compensated into the current keyframe and aggregated with
it, spanning 0.4\,s compared with 0.45\,s for nine nuScenes sweeps.

\paragraph{Camera adaptation.}
The five Waymo camera views are undistorted. Waymo camera focal lengths
($\approx2050$\,px) are larger than those of nuScenes ($\approx1266$\,px).
For BEVFusion, images are resized to match the nuScenes focal length and
cropped to align the principal point with the native configuration.
Since DeepInteraction requires six camera views, the five undistorted Waymo images and a black image occupying the missing rear-camera slot are passed to its original preprocessing pipeline.

\subsection{Baseline detection quality}
\label{sec:supp_eval}

The evaluation follows the matching protocol in the main paper. Predicted
and ground-truth boxes are transformed to the ego frame and reduced to
$(x,y,l,w,\psi)$. On Waymo, eligible ground-truth vehicles (including trucks
and buses) contain at least one LiDAR point and ground truth and predictions are restricted to the
$\pm54$\,m BEV region before matching. On nuScenes, all ground-truth boxes
of the car class are retained. Fewer than $0.5\%$ of matches have a second
ground-truth box within 2\,m.

With the Waymo input adaptation fixed, Table~\ref{tab:supp_detection_quality}
reports the baseline detection quality of each frozen detector over the
entire validation set of each dataset, before conformal calibration.

\begin{table*}[t]
\centering
\scriptsize
\setlength{\tabcolsep}{4pt}
\caption{Baseline detection quality of the frozen detectors on the complete
validation sets of nuScenes and Waymo, using the final input adaptation
for Waymo. Number of matched detections: $n$, precision, recall and median BEV center error
are computed under the matching protocol in the main paper. Results are
pooled over $D_{\mathrm{dev}}$, $D_{\mathrm{cal}}$ and $D_{\mathrm{test}}$.}
\label{tab:supp_detection_quality}
\begin{tabular}{@{}llrrrrr@{}}
\toprule

Dataset & Detector & $n$ & Precision & Recall
 & Med.\ center error (m) \\
\midrule
\multirow{4}{*}{nuScenes}
 & BEVFusion       & 55,706  & 0.784 & 0.696 & 0.181 \\
 & DeepInteraction & 51,988  & 0.850 & 0.650 & 0.172 \\
 & TransFusion-L   & 54,135  & 0.739 & 0.677 & 0.184 \\
 & CenterPoint     & 58,610  & 0.417 & 0.733 & 0.208 \\
\midrule
\multirow{4}{*}{Waymo}
 & BEVFusion       & 133,294 & 0.924 & 0.761 & 0.146 \\
 & DeepInteraction & 110,073 & 0.949 & 0.628 & 0.147 \\
 & TransFusion-L   & 128,506 & 0.891 & 0.734 & 0.151 \\
 & CenterPoint     & 146,751 & 0.588 & 0.838 & 0.170 \\
\bottomrule
\end{tabular}
\end{table*}

\section{Uncertainty-Scale Estimation Details}
\label{supp:scaling}

This section details the inference-time feature selection and the implementation of the uncertainty-scale models. Both procedures use quantile regression with the pinball loss at $\tau=0.90$, defined as
\begin{equation}
\label{eq:supp_pinball}
\rho_\tau\bigl(y,g(X)\bigr)=
\max\bigl\{\tau(y-g(X)),\;(\tau-1)(y-g(X))\bigr\},
\end{equation}
where $y$ is the target variable and $g(X)$ is a quantile regressor estimating its conditional $\tau$-quantile
given $X$.

\subsection{Inference-time feature selection}
\label{sec:supp_selection}

The inference-time feature vector $X$ was selected once, on the nuScenes development set $D_{\mathrm{dev}}$ using BEVFusion detections, from the 11 candidate features listed in Table~\ref{tab:supp_candidates}. All candidates are computed from the detector predictions and
sensor information of the current keyframe, without ground-truth annotations. Angular features
enter as their sine and cosine, so the 11 candidates correspond to 13 numerical inputs.

Selection uses greedy forward selection, starting from a constant-quantile baseline with no features, defined as the empirical 0.90-quantile of the corresponding directional bounding-box residuals over matched detections in $D_{\mathrm{dev}}$. It evaluates candidate features using the out-of-fold pinball loss of directional bounding-box residuals (Eq.~\eqref{eq:supp_pinball}).
The loss is computed under scene-grouped 5-fold cross-validation,
so detections from the same scene remain in the same fold.
The greedy selection is performed independently for the
longitudinal and lateral directional bounding-box residuals,
without combining their losses. Let
$\mathcal{S}_0=\emptyset$ denote the initial feature set and
$\mathcal{L}(\mathcal{S})$ the corresponding axis-specific
out-of-fold pinball loss. At each step $t$, the candidate feature set $G_t$ that minimizes the loss
is selected:
\begin{equation}
\label{eq:supp_greedy}
\begin{aligned}
G_t &= \arg\min_{G\notin\mathcal{S}_{t-1}}
\mathcal{L}(\mathcal{S}_{t-1}\cup\{G\}),\\
\mathcal{S}_t &= \mathcal{S}_{t-1}\cup\{G_t\}.
\end{aligned}
\end{equation}

For each axis, selection stops when the relative loss reduction
falls below 1\%, retaining the previously selected feature set.
The adopted feature vector consists of the first five features
selected along the longitudinal axis: detection confidence, predicted
speed, nearest-neighbor distance, logarithmic sensor range,
and relative heading. Together, they provide the six numerical inputs of $X$, used for all four detectors on nuScenes and Waymo.

\begin{table}[t]
\centering
\scriptsize
\setlength{\tabcolsep}{3pt}
\caption{Candidate inference-time features. $r$ is the BEV distance from the LiDAR sensor to the
predicted box center, $\theta$ the sensor-to-box azimuth and
$\phi=\operatorname{wrap}_\pi(\hat\psi-\theta)$ the relative heading. Selected features are marked
with~\checkmark.}
\label{tab:supp_candidates}
\begin{tabular}{@{}l l c c@{}}
\toprule
Feature & Representation & \# inputs & Selected \\
\midrule
Detection confidence       & detection score                                              & 1 & \checkmark \\
Predicted speed            & $\sqrt{v_x^2+v_y^2}$                                         & 1 & \checkmark \\
Logarithmic sensor range   & $\log(\max(r,10^{-3}))$                                      & 1 & \checkmark \\
Nearest-neighbor distance  & BEV distance to the nearest other detection, capped at 99\,m & 1 & \checkmark \\
Relative heading           & $\sin\phi,\ \cos\phi$                                        & 2 & \checkmark \\
Azimuth                    & $\sin\theta,\ \cos\theta$                                    & 2 & \\
Crowding                   & number of other detections within 10\,m                      & 1 & \\
Predicted length           & $\hat\ell$                                                   & 1 & \\
Predicted width            & $\hat w$                                                     & 1 & \\
Predicted height           & $\hat h$                                                     & 1 & \\
Camera-seam distance       & angle between $\theta$ and the nearest boundary of adjacent camera views & 1 & \\
\midrule
\multicolumn{2}{@{}l}{Total: 11 features}                                                 & 13 & 6 \\
\bottomrule
\end{tabular}
\end{table}

\subsection{Uncertainty-scale models}
\label{sec:supp_fitting}

For each detector and dataset, three histogram gradient-boosted quantile regressors are fitted on
the matched detections of that dataset's $D_{\mathrm{dev}}$ (60 scenes for nuScenes, 62 for Waymo).
Two of them provide per-axis adaptive uncertainty scaling: $g^{\mathrm{lon}}(X)$ is fitted to
$d^{\mathrm{lon}}(\hat B,B)$ and $g^{\mathrm{lat}}(X)$ to $d^{\mathrm{lat}}(\hat B,B)$. The third,
$g(X)$, provides uniform uncertainty scaling and is fitted to the signed maximum directional residual:
$\max\{d^{\mathrm{lon}}(\hat B,B),d^{\mathrm{lat}}(\hat B,B)\}$. All regressors are trained using the pinball loss defined in Eq.~\eqref{eq:supp_pinball}, with the hyperparameter configuration specified in Table~\ref{tab:supp_gbt}. This configuration was fixed on nuScenes $D_{\mathrm{dev}}$ and is used unchanged for all detectors and for Waymo. The regressors are not refitted on
$D_{\mathrm{cal}}$ or $D_{\mathrm{test}}$.

\begin{table}[t]
\centering
\scriptsize
\caption{Configuration of the gradient-boosted quantile regressors, shared by all detectors, targets and datasets. All remaining parameters are set to their default values in scikit-learn.}
\label{tab:supp_gbt}
\begin{tabular}{@{}l l@{}}
\toprule
Parameter & Value \\
\midrule
Loss / quantile level $\tau$       & pinball / 0.90 \\
Boosting iterations                & 80 (every nuScenes fit used all 80) \\
Learning rate                      & 0.15 \\
Max.\ leaf nodes                   & 15 \\
Min.\ samples per leaf             & 200 \\
\bottomrule
\end{tabular}
\end{table}

The lower bounds for per-axis and uniform uncertainty scaling
are defined, respectively, as
\begin{equation}
\begin{aligned}
\epsilon_a
&= \max\left\{\epsilon_{\min},
Q_{0.01}\bigl(\{g^a(X):X\in\mathcal X_{\mathrm{dev}}\}\bigr)\right\},\\
\epsilon
&= \max\left\{\epsilon_{\min},
Q_{0.01}\bigl(\{g(X):X\in\mathcal X_{\mathrm{dev}}\}\bigr)\right\},
\end{aligned}
\end{equation}
where $\epsilon_{\min}=0.075$\,m and the uniform scale is
$\hat u(X)=\max\{g(X),\epsilon\}$.
Table~\ref{tab:supp_scale_models} lists the resulting values.
For every regressor on both datasets, the first percentile
exceeds $\epsilon_{\min}$, so the lower bounds equal the
corresponding first percentiles.

Table~\ref{tab:supp_scale_models} also reports how much each fitted scale reduces the pinball loss on the calibration scenes, which are not used for fitting, relative to a constant scale. Every regressor improves on the constant scale, by 7.8--37.4\% on nuScenes and 18.5--36.0\% on Waymo. On nuScenes the reduction is larger for $\hat u^{\mathrm{lat}}$ than for $\hat u^{\mathrm{lon}}$ for every detector; on Waymo the two are comparable, with the lateral scale ahead for DeepInteraction and CenterPoint and slightly behind for BEVFusion and TransFusion-L.

\begin{table}[t]
\centering
\scriptsize
\setlength{\tabcolsep}{3.5pt}
\caption{Uncertainty-scale regressors, fitted separately for each detector and dataset.
$n_{\mathrm{dev}}$: matched detections in $D_{\mathrm{dev}}$ used for fitting. $\epsilon$: regressor-specific lower bound of the
uncertainty scale, in metres. $\Delta\rho$: reduction (\%) of the mean pinball loss
($\tau=0.90$) over the matched detections of $D_{\mathrm{cal}}$, relative to a constant scale equal
to the 0.90-quantile of the same residual over all matched detections of $D_{\mathrm{dev}}$.}
\label{tab:supp_scale_models}
\begin{tabular}{@{}ll c cc cc cc@{}}
\toprule
& & & \multicolumn{2}{c}{$\hat u^{\mathrm{lon}}(X)$} & \multicolumn{2}{c}{$\hat u^{\mathrm{lat}}(X)$}
& \multicolumn{2}{c}{$\hat u(X)$} \\
\cmidrule(lr){4-5}\cmidrule(lr){6-7}\cmidrule(lr){8-9}
Dataset & Detector & $n_{\mathrm{dev}}$ & $\epsilon$ & $\Delta\rho$ & $\epsilon$ & $\Delta\rho$
& $\epsilon$ & $\Delta\rho$ \\
\midrule
nuScenes & BEVFusion       & 22{,}958 & 0.168 & 11.9 & 0.134 & 28.1 & 0.221 & 27.7 \\
& DeepInteraction & 21{,}324 & 0.248 &  7.8 & 0.195 & 28.4 & 0.284 & 24.3 \\
& TransFusion-L   & 22{,}205 & 0.162 & 12.7 & 0.124 & 27.4 & 0.201 & 26.7 \\
& CenterPoint     & 24{,}079 & 0.201 & 17.8 & 0.129 & 37.4 & 0.226 & 34.9 \\
\midrule

Waymo    & BEVFusion       & 42{,}566 & 0.159 & 19.9 & 0.217 & 19.2 & 0.239 & 28.4 \\
& DeepInteraction & 35{,}572 & 0.282 & 18.5 & 0.244 & 23.4 & 0.333 & 25.7 \\
& TransFusion-L   & 40{,}937 & 0.118 & 20.8 & 0.189 & 19.0 & 0.203 & 30.3 \\
& CenterPoint     & 46{,}246 & 0.179 & 23.8 & 0.245 & 33.8 & 0.264 & 36.0 \\
\bottomrule
\end{tabular}
\end{table}

\section{Baselines and Joint-Coverage Rules}
\label{supp:baselines}
This section specifies the calibration baselines and the joint-coverage rules compared in the main
paper. Calibration scene $k\in\{1,\dots,K\}$ of $D_{\mathrm{cal}}$ contains $n_k$ matched detections,
and $N=\sum_{k=1}^{K}n_k$. For detection $i$ of scene $k$, the normalized directional residuals are
\begin{equation}
  z^{a}_{k,i}=\frac{d^{a}(\hat B_{k,i},B_{k,i})}{\hat u^{a}(X_{k,i})},
  \qquad a\in\{\mathrm{lon},\mathrm{lat}\},
  \label{eq:supp_norm_residual}
\end{equation}
so that the box-containment nonconformity score is
$s_{k,i}=\max\{0,z^{\mathrm{lon}}_{k,i},z^{\mathrm{lat}}_{k,i}\}$. Bonferroni and max-rank produce
one threshold per axis, $\hat q^{\mathrm{lon}}$ and $\hat q^{\mathrm{lat}}$. The corresponding
conformal prediction region is
\begin{equation}
  \widetilde B_{k,i}(\hat q^{\mathrm{lon}},\hat q^{\mathrm{lat}})
  =\operatorname{Rect}\left(\hat{\mathbf p}_{k,i},\,
  \hat\ell_{k,i}+2\hat q^{\mathrm{lon}}\hat u^{\mathrm{lon}}(X_{k,i}),\,
  \hat w_{k,i}+2\hat q^{\mathrm{lat}}\hat u^{\mathrm{lat}}(X_{k,i}),\,\hat\psi_{k,i}\right),
  \label{eq:supp_axis_region}
\end{equation}
which reduces to $\widetilde B_{k,i}(\hat q)$ when $\hat q^{\mathrm{lon}}=\hat q^{\mathrm{lat}}=\hat q$.
As in Step~1 of the proof of Proposition~\ref{prop:supp_coverage}, $B_{k,i}$ is contained in this
region if and only if $z^{a}_{k,i}\le\hat q^{a}$ for both $a$.

\subsection{Calibration baselines}
\label{sec:supp_calibration_baselines}

\paragraph{Object-level calibration.}
All $N$ calibration scores are pooled, regardless of scene, and the conformal threshold is
\begin{equation}
  \hat q_{\mathrm{obj}}=s_{(\lceil(N+1)(1-\alpha)\rceil)},
  \label{eq:supp_object}
\end{equation}
the $\lceil(N+1)(1-\alpha)\rceil$-th smallest of the pooled scores. If detections were exchangeable,
this would give $\mathbb P[s_{\mathrm{new}}\le\hat q_{\mathrm{obj}}]\ge1-\alpha$ for a single new
detection. The statement concerns one detection, not the within-scene detection coverage
$\operatorname{Cov}_{K+1}$ of a new scene. Scene-level exchangeability does not imply
detection-level exchangeability, so this
object-level guarantee is not established
under our assumptions.

\paragraph{Hierarchical conformal prediction (HCP).}
HCP~\cite{lee2023hierarchical} treats scenes as exchangeable groups and weights each detection by
the inverse size of its scene. With
$\operatorname{Cov}_k(q)=\frac{1}{n_k}\sum_{i=1}^{n_k}\mathbbm{1}[s_{k,i}\le q]$, the threshold is
the $(1-\beta)$-quantile of the weighted distribution that places mass $1/((K+1)n_k)$ on each
score $s_{k,i}$ and mass $1/(K+1)$ on $+\infty$:
\begin{equation}
  \hat q_{\mathrm{HCP}}=\inf\left\{q:\ \frac{1}{K+1}\sum_{k=1}^{K}\operatorname{Cov}_k(q)\ \ge\ 1-\beta\right\}.
  \label{eq:supp_hcp}
\end{equation}
Every scene contributes equal total weight, whatever its number of detections. Under scene-level
exchangeability, this threshold satisfies
$\mathbb E\bigl[\operatorname{Cov}_{K+1}(\hat q_{\mathrm{HCP}})\bigr]\ge1-\beta$. It controls the
expected within-scene detection coverage of a new scene, whereas scene-level calibration controls
$\mathbb P\bigl[\operatorname{Cov}_{K+1}(\hat q)\ge1-\beta\bigr]$. HCP uses only $\beta$.

\subsection{Joint-coverage rules}
\label{sec:supp_joint_rules}

All rules use the normalized directional residuals of Eq.~\eqref{eq:supp_norm_residual} with the
same per-axis adaptive uncertainty scales applied under
scene-level calibration.

\paragraph{Max-score \cite{andeol2023confident}.}
The two normalized residuals are combined into the single score $s_{k,i}$ of the main paper. The
threshold is $\hat q_{\mathrm{obj}}$ under object-level calibration and $\hat q$ under scene-level
calibration, where its guarantee is Proposition~\ref{prop:supp_coverage}.

\paragraph{Bonferroni \cite{de2022object}.}
Each axis is calibrated separately, with half of the error budget. Under object-level calibration,
$\hat q^{a}$ is the $\lceil(N+1)(1-\alpha/2)\rceil$-th smallest of the pooled $z^{a}_{k,i}$. Under
scene-level calibration, the two-level procedure is applied to each axis with error budgets $\beta/2$
within scenes and $\alpha/2$ across scenes:
\begin{equation}
  T^{a}_k=z^{a}_{k,(\lceil(1-\beta/2)n_k\rceil)},\qquad
  \hat q^{a}=T^{a}_{(\lceil(K+1)(1-\alpha/2)\rceil)},\qquad a\in\{\mathrm{lon},\mathrm{lat}\}.
  \label{eq:supp_bonferroni}
\end{equation}
Let $\operatorname{Cov}^{a}_{K+1}(q)$ denote the fraction of detections of the new scene with
$z^{a}\le q$. 
For every detector and split reported here, both per-axis thresholds are positive, so Step~1 of the proof applies with $\hat q^{a}\ge 0$.
Proposition~\ref{prop:supp_coverage}, applied to each axis at $(\alpha/2,\beta/2)$,
gives $\mathbb P[\operatorname{Cov}^{a}_{K+1}(\hat q^{a})\ge1-\beta/2]\ge1-\alpha/2$. By a union
bound over the two axes, both events hold simultaneously with probability at least $1-\alpha$. On that event, each axis leaves at most a fraction
$\beta/2$ of the scene's detections uncovered, so
the union of the two sets of uncovered detections
contains at most a fraction $\beta$.
Consequently,
\begin{equation}
  \mathbb P\left[\operatorname{Cov}_{K+1}(\hat q^{\mathrm{lon}},\hat q^{\mathrm{lat}})\ge1-\beta\right]\ge1-\alpha .
  \label{eq:supp_bonferroni_guarantee}
\end{equation}

\paragraph{Max-rank \cite{timans2024adaptive,timans2023maxrank}.}
The normalized residuals are converted into ranks against a fixed reference before they are
combined. For each axis, the reference $\mathcal R^{a}$ consists of the out-of-fold normalized
residuals of the matched detections in $D_{\mathrm{dev}}$, obtained under scene-grouped 5-fold
cross-validation. Each fold's residuals are normalized by a scale fitted on the other folds. With
$M_a=|\mathcal R^{a}|$, the empirical distribution function of the reference and the max-rank score
are
\begin{equation}
  F_a(z)=\frac{1}{M_a}\bigl|\{t\in\mathcal R^{a}:t\le z\}\bigr|,\qquad
  v_{k,i}=\max\bigl\{F_{\mathrm{lon}}(z^{\mathrm{lon}}_{k,i}),\,F_{\mathrm{lat}}(z^{\mathrm{lat}}_{k,i})\bigr\}.
  \label{eq:supp_maxrank}
\end{equation}

The score $v_{k,i}$ replaces $s_{k,i}$ in the
calibration procedure. Under object-level calibration,
the pooled rank scores yield
$\hat q_v=v_{(\lceil(N+1)(1-\alpha)\rceil)}$.
Under scene-level calibration, the scene-level
nonconformity score is
$T_k^v=v_{k,(\lceil(1-\beta)n_k\rceil)}$,
and the conformal threshold is
$\hat q_v=T^v_{(r)}$, where
$r=\lceil(K+1)(1-\alpha)\rceil$. The rank threshold is
mapped back to one threshold per axis using the same reference,


\begin{equation}
\hat q^{a}=
\begin{cases}
\max\left\{0,\,
\mathcal R^{a}_{(\lfloor\hat q_v M_a\rfloor+1)}
\right\}, & 0\le\hat q_v<1,\\
+\infty, & \hat q_v\ge1,
\end{cases}
\qquad a\in\{\mathrm{lon},\mathrm{lat}\}.
\label{eq:supp_maxrank_threshold}
\end{equation}

This mapping ensures that $v_{k,i}\le\hat q_v$
implies $z^{a}_{k,i}\le\hat q^{a}$ for both axes.
The resulting prediction regions may be conservative
at empirical reference boundaries.
Since the reference is fixed on $D_{\mathrm{dev}}$
before calibration, the rank-based scores remain
exchangeable across calibration and new scenes. 
Under scene-level calibration, applying Proposition~\ref{prop:supp_coverage} to these scores, together with the threshold mapping above, yields $\mathbb P[\operatorname{Cov}_{K+1}(\hat q^{\mathrm{lon}},\hat q^{\mathrm{lat}})\ge1-\beta]\ge1-\alpha$.

\section{Additional Experimental Results}
\label{supp:results}
\providecommand{\PH}[1]{\textbf{[#1]}}

The main results (\Cref{sec:main_results}) use one fixed scene-level split per dataset. To assess sensitivity to the choice of split, the evaluation is repeated over 20 scene-level splits, including the fixed split and 19 additional random splits. Each split retains the same development, calibration and test set sizes: 60/45/45 scenes for nuScenes and 62/70/70 for Waymo.

For each repeated split, the uncertainty-scale models are refitted on $D_{\mathrm{dev}}$, the conformal thresholds are recomputed on $D_{\mathrm{cal}}$, and performance is evaluated on $D_{\mathrm{test}}$. The feature definitions, regressor hyperparameters, Waymo input adaptation and $\alpha=\beta=0.10$ remain fixed across repetitions. Only scenes with at least one matched detection ($n_k\geq 1$) are included in calibration and evaluation.

Both SSR and $\mathrm{Cov}_{p}$ are computed separately for each repetition and reported as means across the 20 repetitions. AR is computed as the median area ratio over matched test detections within each repetition, then averaged across repetitions. This repeated-split evaluation assesses sensitivity to the scene-level split rather than providing independent held-out evaluations.

\begin{figure*}[t]
\centering
\includegraphics[width=\textwidth]{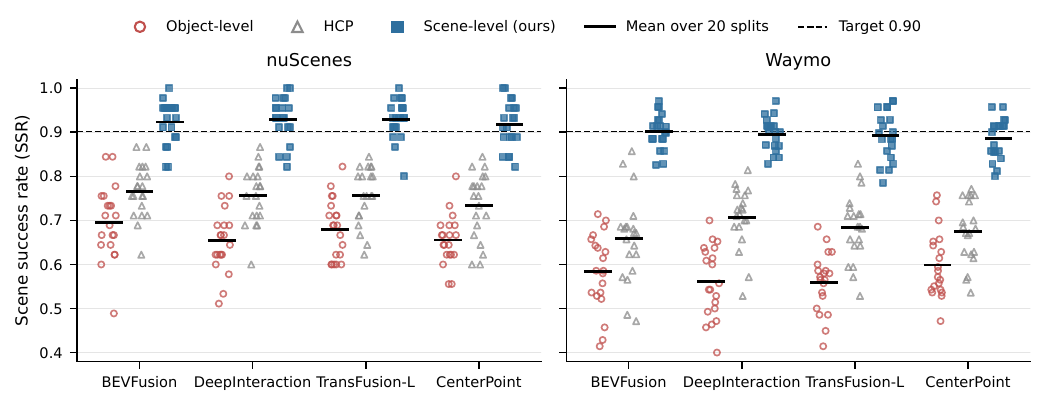}
\caption{Scene success rate of each of the 20 repeated-splits under per-axis adaptive scaling
($\alpha=\beta=0.10$). Each marker is one partition, the black bars are the means reported in
\Cref{tab:supp_rep_calibration}, and the dashed line is the target $1-\alpha=0.90$.}
\label{fig:supp_ssr_repeats}
\end{figure*}
\subsection{Object-level, hierarchical and scene-level calibration}

Table~\ref{tab:supp_rep_calibration} reports the repeated-split comparison of object-level, hierarchical and scene-level calibration under per-axis adaptive scaling. The results are consistent with the fixed-split findings:
\begin{itemize}
  \item \emph{Object-level calibration} achieves approximately 90\% pooled detection coverage on both datasets ($\mathrm{Cov}_p=$ 90.6--90.9\% on nuScenes and 89.8--90.0\% on Waymo). On average, however, only 65.4--69.6\% of nuScenes test scenes and 55.9--59.9\% of  Waymo test scenes meet the within-scene requirement.
  \item \emph{HCP} raises SSR to 73.4--76.7\% on nuScenes and 65.9--70.7\% on Waymo. This is still well below the
        target.
  \item \emph{Scene-level calibration} raises SSR to 91.8--93.0\% on nuScenes and 88.7--90.2\% on Waymo.
\end{itemize}
The Waymo averages are slightly below 90\% for three detectors. The guarantee holds in expectation over random
calibration and test sets, and the per-repetition Waymo SSR has a standard deviation of 3.7--5.6 points, so the
standard error of a 20-repetition average is about 0.8--1.3 points even if the repetitions were independent. All
three shortfalls (0.4--1.3 points) are within about one standard error.
Averaged across the 20 repetitions, neither
object-level calibration nor HCP reaches an
SSR of 90\% for any detector on either dataset. \Cref{fig:supp_ssr_repeats} shows the SSR of every split. Object-level calibration and HCP stay below the target
in all 20 partitions for every detector, with a maximum of 84.4\% and 86.7\%, respectively. Scene-level calibration
varies around the target, between 80.0\% and 100\% on nuScenes and between 78.6\% and 97.1\% on Waymo, as expected
for a guarantee that holds in expectation over calibration and test sets of 45 and 70 scenes. As on the fixed split, the higher scene success comes with larger regions. Compared with
object-level calibration, the median area ratio increases by 0.35--0.45 on nuScenes and 0.17--0.22 on Waymo.

\begin{table*}[t]
\centering
\scriptsize
\caption{Repeated-split comparison of object-level, hierarchical
and scene-level calibration under per-axis adaptive scaling.
Results are averaged over 20 scene-level splits
($\alpha=\beta=0.10$). The corresponding
fixed-split results are in \Cref{tab:calibration_comparison}.}
\label{tab:supp_rep_calibration}
\begin{tabular}{@{}llccccccccc@{}}
\toprule
\multirow{2}{*}{Dataset} & \multirow{2}{*}{Detector}
& \multicolumn{3}{c}{Object-level} & \multicolumn{3}{c}{HCP} & \multicolumn{3}{c}{Scene-level (ours)} \\
\cmidrule(lr){3-5}\cmidrule(lr){6-8}\cmidrule(lr){9-11}
& & $\mathrm{Cov}_{p}$ (\%) & SSR (\%) & AR & $\mathrm{Cov}_{p}$ (\%) & SSR (\%) & AR
  & $\mathrm{Cov}_{p}$ (\%) & SSR (\%) & AR \\
\midrule
\multirow{4}{*}{nuScenes}
& BEVFusion       & 90.9 & 69.6 & 2.01 & 92.2 & 76.7 & 2.07 & 95.9 & \textbf{92.3} & 2.36 \\
& DeepInteraction & 90.7 & 65.4 & 2.22 & 92.3 & 75.7 & 2.30 & 96.3 & \textbf{93.0} & 2.67 \\
& TransFusion-L   & 90.7 & 68.0 & 1.97 & 91.9 & 75.7 & 2.02 & 95.9 & \textbf{93.0} & 2.36 \\
& CenterPoint     & 90.6 & 65.6 & 2.15 & 92.0 & 73.4 & 2.22 & 95.6 & \textbf{91.8} & 2.57 \\
\midrule
\multirow{4}{*}{Waymo}
& BEVFusion       & 89.8 & 58.4 & 1.78 & 90.7 & 65.9 & 1.81 & 94.3 & \textbf{90.2} & 1.96 \\
& DeepInteraction & 90.0 & 56.0 & 2.14 & 91.4 & 70.7 & 2.19 & 94.2 & \textbf{89.6} & 2.35 \\
& TransFusion-L   & 89.8 & 55.9 & 1.68 & 91.0 & 68.4 & 1.71 & 94.2 & \textbf{89.2} & 1.85 \\
& CenterPoint     & 89.9 & 59.9 & 2.09 & 90.7 & 67.4 & 2.12 & 93.6 & \textbf{88.7} & 2.31 \\
\bottomrule
\end{tabular}
\end{table*}

\subsection{Uncertainty scaling ablation}

Table~\ref{tab:supp_rep_scaling} reports the repeated-split
uncertainty-scaling ablation under scene-level calibration.
Per-axis adaptive scaling gives the smallest median area ratio
for every detector on both datasets. It
reduces AR relative to no scaling by 21.0--40.6\% on nuScenes and 26.1--45.1\% on Waymo, and it is also smaller than
uniform scaling in every case. CenterPoint benefits most, with an unscaled AR above 4 on both datasets. SSR changes little across the three scaling choices. On Waymo, the unscaled regions reach a slightly higher SSR
(90.8--91.7\% vs.\ 88.7--90.2\%), but their median area ratio is 35--82\% larger.

\begin{table}[t]
\centering
\scriptsize
\setlength{\tabcolsep}{4pt}
\caption{Repeated-split uncertainty-scaling ablation under
scene-level calibration. Results are averaged over 20 scene-level splits ($\alpha=\beta=0.10$). Fixed-split results are in \Cref{tab:scaling_comparison}.}
\label{tab:supp_rep_scaling}
\begin{tabular}{@{}llcccccc@{}}
\toprule
\multirow{2}{*}{Dataset} & \multirow{2}{*}{Detector}
& \multicolumn{2}{c}{No scaling} & \multicolumn{2}{c}{Uniform} & \multicolumn{2}{c}{Adaptive Scaling} \\
\cmidrule(lr){3-4}\cmidrule(lr){5-6}\cmidrule(lr){7-8}
& & SSR (\%) & AR & SSR (\%) & AR & SSR (\%) & AR \\
\midrule
\multirow{4}{*}{nuScenes}
& BEVFusion       & 92.8 & 3.36 & 92.3 & 2.52 & 92.3 & \textbf{2.36} \\
& DeepInteraction & 91.2 & 3.38 & 92.9 & 2.87 & 93.0 & \textbf{2.67} \\
& TransFusion-L   & 91.6 & 3.05 & 92.4 & 2.49 & 93.0 & \textbf{2.36} \\
& CenterPoint     & 91.8 & 4.33 & 92.1 & 2.69 & 91.8 & \textbf{2.57} \\
\midrule
\multirow{4}{*}{Waymo}
& BEVFusion       & 90.8 & 2.67 & 90.3 & 2.00 & 90.2 & \textbf{1.96} \\
& DeepInteraction & 91.5 & 3.18 & 90.7 & 2.53 & 89.6 & \textbf{2.35} \\
& TransFusion-L   & 91.1 & 2.51 & 89.9 & 1.87 & 89.2 & \textbf{1.85} \\
& CenterPoint     & 91.7 & 4.21 & 89.9 & 2.47 & 88.7 & \textbf{2.31} \\
\bottomrule
\end{tabular}
\end{table}

\subsection{Joint-coverage rules comparison}

Table~\ref{tab:supp_rep_joint} reports the repeated-split
comparison of joint-coverage rules under scene-level calibration. Bonferroni is the
most conservative rule, with SSR of 96.8--98.3\% on nuScenes and 97.8--98.6\% on Waymo. Its regions are larger, with
a median area ratio higher than max-score by 0.43--0.54 on nuScenes and 0.14--0.24 on Waymo. Max-rank and
max-score give nearly identical regions (AR within 0.03) and comparable SSR on both datasets. This supports adopting
max-score as the simpler of the two.

\begin{table}[t]
\centering
\scriptsize
\setlength{\tabcolsep}{4pt}
\caption{Repeated-split comparison of joint-coverage rules
under scene-level calibration. Results are averaged over
20 scene-level splits ($\alpha=\beta=0.10$). Fixed-split results are in \Cref{tab:joint_rules_all}.}
\label{tab:supp_rep_joint}
\begin{tabular}{@{}llcccccc@{}}
\toprule
\multirow{2}{*}{Dataset} & \multirow{2}{*}{Detector}
& \multicolumn{2}{c}{Bonferroni} & \multicolumn{2}{c}{Max-rank} & \multicolumn{2}{c}{Max-score (used)} \\
\cmidrule(lr){3-4}\cmidrule(lr){5-6}\cmidrule(lr){7-8}
& & SSR (\%) & AR & SSR (\%) & AR & SSR (\%) & AR \\
\midrule
\multirow{4}{*}{nuScenes}
& BEVFusion       & 98.3 & 2.83 & 92.2 & 2.35 & 92.3 & 2.36 \\
& DeepInteraction & 97.1 & 3.15 & 93.2 & 2.68 & 93.0 & 2.67 \\
& TransFusion-L   & 97.4 & 2.79 & 92.7 & 2.37 & 93.0 & 2.36 \\
& CenterPoint     & 96.8 & 3.11 & 91.7 & 2.57 & 91.8 & 2.57 \\
\midrule
\multirow{4}{*}{Waymo}
& BEVFusion       & 97.8 & 2.11 & 89.7 & 1.94 & 90.2 & 1.96 \\
& DeepInteraction & 98.6 & 2.59 & 89.5 & 2.35 & 89.6 & 2.35 \\
& TransFusion-L   & 98.2 & 1.99 & 88.5 & 1.82 & 89.2 & 1.85 \\
& CenterPoint     & 98.5 & 2.55 & 88.9 & 2.28 & 88.7 & 2.31 \\
\bottomrule
\end{tabular}
\end{table}

\subsection{Qualitative results on Waymo}
\label{sec:supp_waymo_qualitative}

\begin{figure*}[!t]
    \centering
    \begin{minipage}[t]{0.49\textwidth}
        \centering
        \includegraphics[width=\linewidth]
        {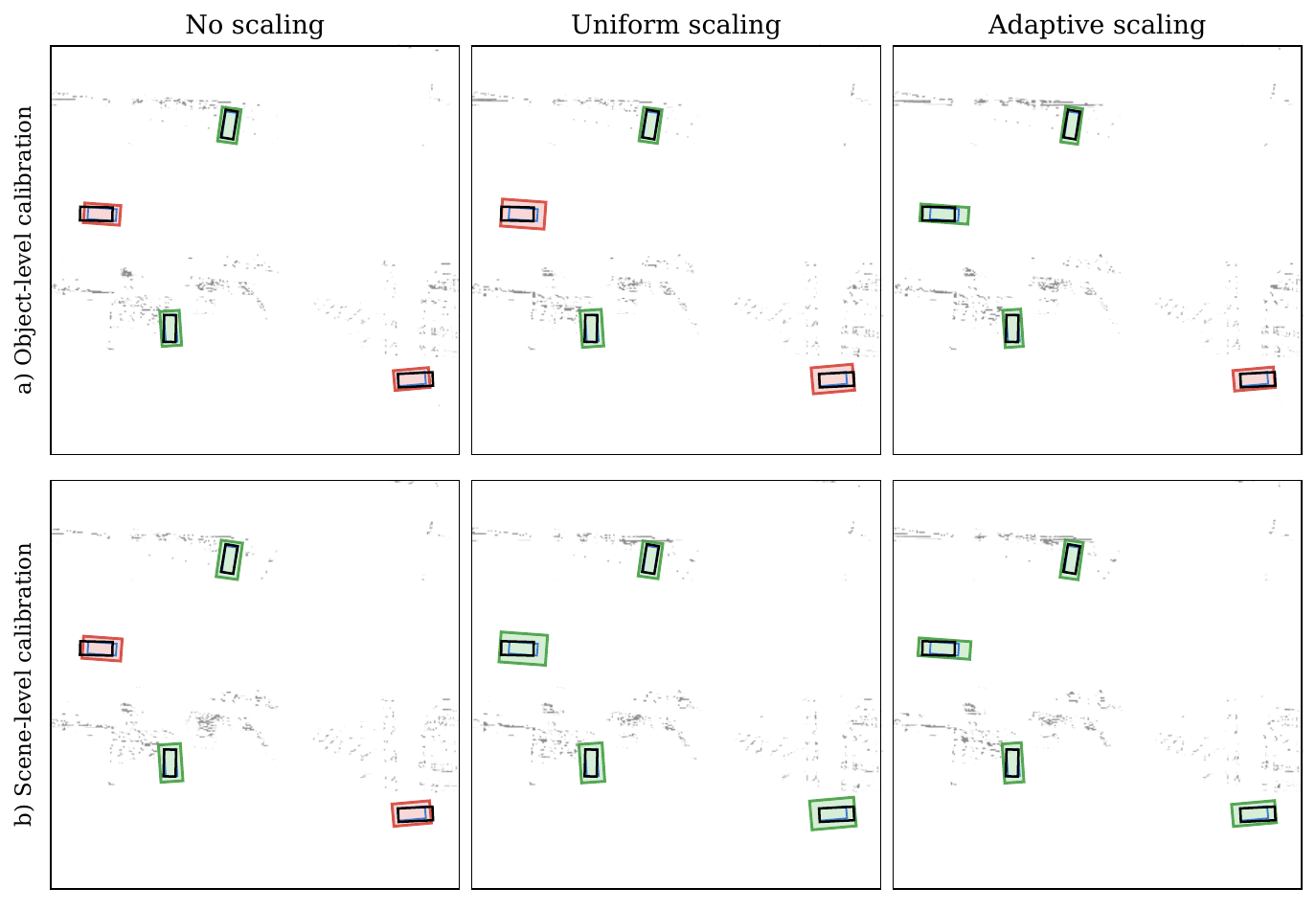}
        \par\small (a) Within-scene detection coverage $\geq 90\%$
    \end{minipage}
    \hfill
    \begin{minipage}[t]{0.49\textwidth}
        \centering
        \includegraphics[width=\linewidth]
        {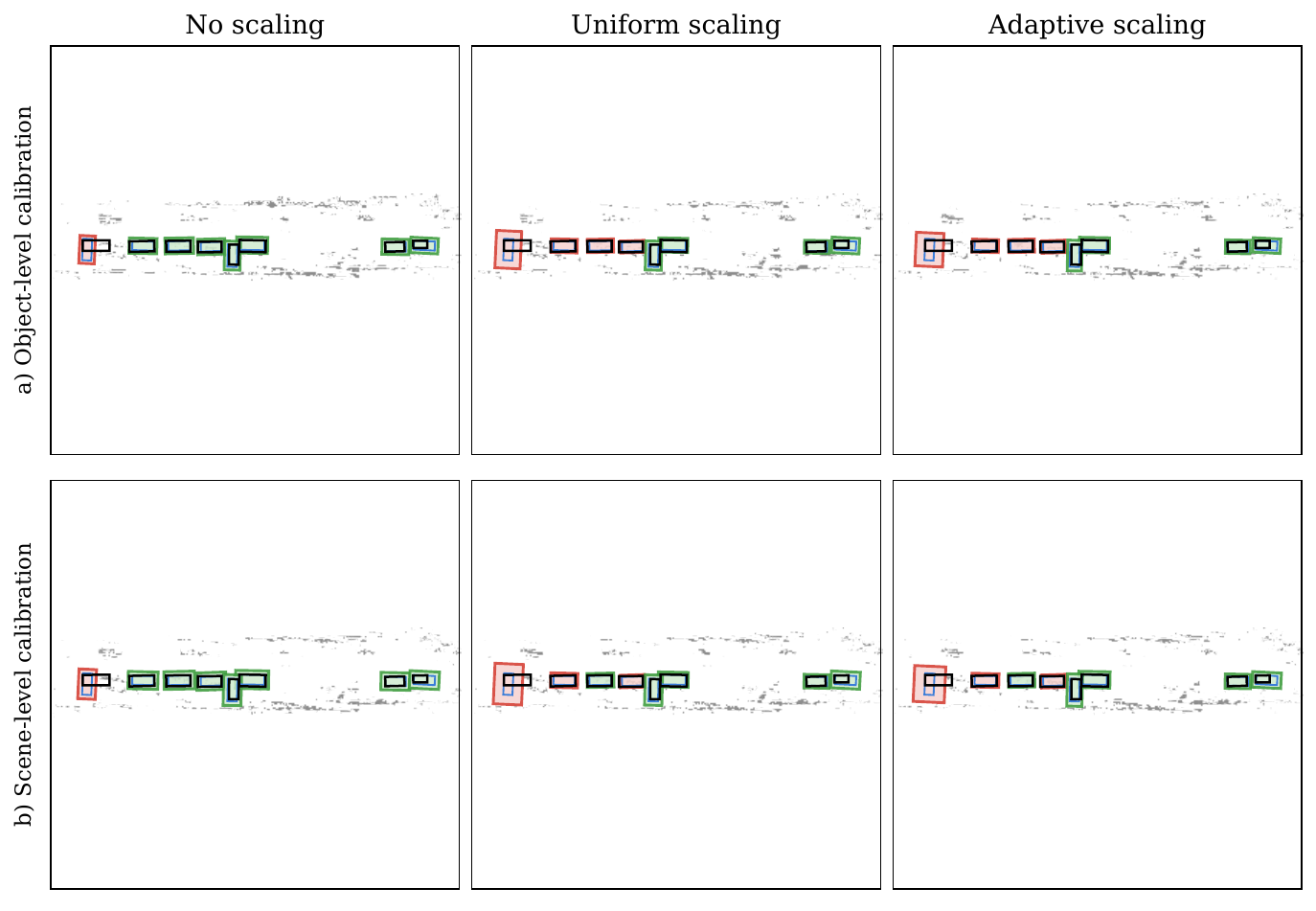}
        \par\small (b) Within-scene detection coverage $< 90\%$
    \end{minipage}
\caption{\textbf{Representative BEV frames from driving scenes on Waymo.}
Comparison of object-level and scene-level calibration under no scaling, uniform scaling, and per-axis adaptive
scaling:
(a) A scene achieving at least 90\% within-scene detection coverage under the proposed method, where scene-level
adaptive scaling recovers coverage for previously uncovered vehicles.
(b) A scene falling below 90\% within-scene detection coverage, where closely parked vehicles and a prediction
with a large heading error remain uncovered.
Black boxes denote ground truth, blue boxes denote predictions, gray points are LiDAR returns, and green and red
regions indicate successful and failed ground-truth containment, respectively.}
    \label{fig:supp_waymo_qualitative}
\end{figure*}

\Cref{fig:supp_waymo_qualitative} shows qualitative examples from two Waymo test scenes of the fixed split,
using BEVFusion. In the scene of \Cref{fig:supp_waymo_qualitative}(a), only
scene-level calibration with per-axis adaptive scaling meets the within-scene requirement, with 91.2\% detection
coverage, compared with 87.4\% for scene-level uniform scaling and 81.9\% without scaling. In the shown frame, it
contains all four matched vehicles, whereas object-level adaptive scaling misses one. The scene of
\Cref{fig:supp_waymo_qualitative}(b) falls below the requirement under scene-level adaptive scaling (86.7\%). In the
shown frame, three of eight vehicles remain uncovered: the regions of the closely parked vehicles stay tight, and one
prediction has a large heading error. In this scene, scene-level calibration without scaling reaches 94.4\%.

\end{document}